\PassOptionsToPackage{hyphens}{url}
\documentclass[onecolumn]{c2alab}

\usepackage{amssymb}
\usepackage{float,tabularx,needspace,wrapfig}
\newtheorem{proposition}{Proposition}
\newcommand{\finding}[2]{%
  \par\addvspace{0.55\baselineskip}%
  \noindent{\sffamily\bfseries\textcolor{c2alabprimary}{Finding #1.}\enspace #2}%
  \par\nopagebreak[4]\vspace{0.2\baselineskip}\noindent\ignorespaces
}

\title{CAPE-VLA: Correntropy-Based Progressive Robust Learning for Continuous-Action VLA Models}
\author[1*]{\href{https://openreview.net/profile?id=\string~Dakai_Wang1}{Dakai Wang}}
\author[1*]{\href{https://openreview.net/profile?id=\string~Shuanghao_Bai1}{Shuanghao Bai}}
\author[1\dagger]{\href{https://openreview.net/profile?id=\string~Lei_Xing5}{Lei Xing}}
\author[1]{\href{https://openreview.net/profile?id=\string~Haoran_Zhang63}{Haoran Zhang}}
\author[1]{\href{https://openreview.net/profile?id=\string~Wanqi_Zhou2}{Wanqi Zhou}}
\author[1]{\href{https://openreview.net/profile?id=\string~Yicong_He1}{Yicong He}}
\author[1]{\href{https://openreview.net/profile?id=\string~Badong_Chen1}{Badong Chen}}
\affiliation[1]{Institute of Artificial Intelligence and Robotics, Xi'an Jiaotong University}
\contribution[*]{Equal Contribution}
\contribution[\dagger]{Corresponding Author (\email{xingl@xjtu.edu.cn})}
\metadata[Code]{\url{https://github.com/Cognition2Action-Lab/CAPE-VLA}}
\metadata[Project]{\url{https://cognition2action-lab.github.io/CAPE-VLA/}}
\abstract{
Vision-Language-Action (VLA) models remain vulnerable to multi-source perturbations, including visual degradation, action disturbances, and environmental changes, which can impair closed-loop execution during deployment. Training with heterogeneous perturbations introduces two challenges: complex perturbations may interfere with nominal skill acquisition, while extreme residuals may dominate optimization under quadratic objectives. We propose \textbf{CAPE-VLA}, a training framework that jointly regulates perturbation exposure and residual influence. Action-Chunk Maximum Correntropy Criterion (AC-MCC) applies a position-wise correntropy penalty that preserves locally quadratic supervision while providing bounded, redescending influence in residual space. Structured Robust Curriculum Training (SRCT) progressively introduces atomic and compositional perturbations after clean behavior acquisition, followed by clean-dominant recovery. Furthermore, we theoretically establish that SRCT modulates the residual-gradient bound of AC-MCC through perturbation exposure, providing a principled basis for balancing perturbation robustness and nominal task performance. Experiments on LIBERO show that AC-MCC improves clean-task performance across Transformer-, diffusion-, and flow-matching-based policies. With a Qwen-$\pi_0$ backbone, CAPE-VLA improves average task success rates from 33.3\% to 86.0\% under ten medium-severity atomic perturbations, from 39.9\% to 94.0\% under seven low-severity compositional perturbations, and from 59.3\% to 85.2\% under six low-severity held-out perturbations, while maintaining a clean-task success rate of 96.8\%. Real-robot experiments across four manipulation tasks and four perturbations show an improvement from 26.6\% to 65.6\%. CAPE-VLA requires no modification to the inference-time architecture.
}

\begin{document}
\maketitle

\begin{figure}[H]
  \centering
  \includegraphics[width=\linewidth]{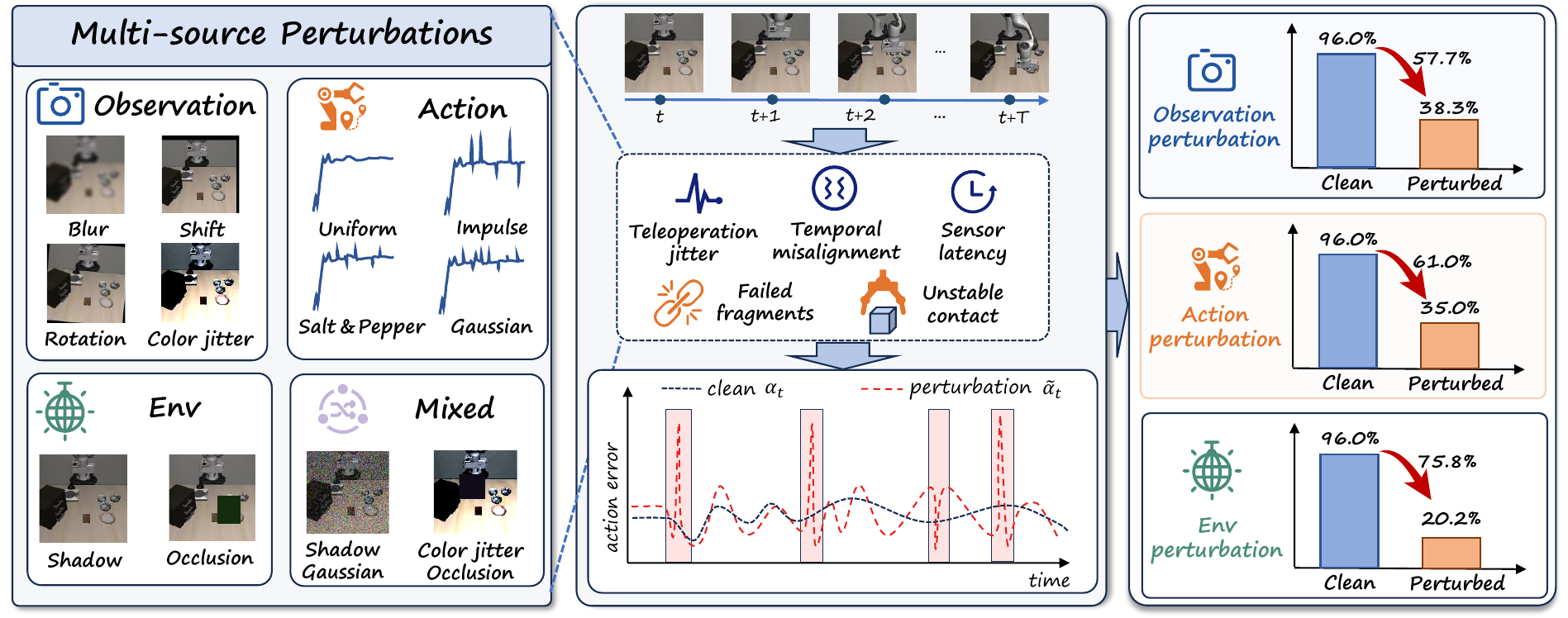}
  \caption{Overview and motivation. \textbf{Left:} observation perturbations arise from sensor degradation or camera motion; action perturbations from transmission, timing, or execution errors; environment perturbations from illumination changes or occlusion; and mixed perturbations from their co-occurrence. \textbf{Middle:} these disturbances induce localized outliers in action sequences. \textbf{Right:} the resulting instability degrades task success rates (TSR, \%) across perturbation channels.}
  \label{fig:motivation}
\end{figure}

\section{Introduction}

Vision-Language-Action (VLA) models learn language-conditioned manipulation policies that map visual observations and instructions directly to robot actions~\cite{bai2026embodied,brohan2023rt1,zitkovich2023rt2,octo2024octo,kim2024openvla,black2025pi0}. During deployment, these policies encounter degraded visual observations, camera displacement, control noise, and changes in scene appearance or object visibility. Disturbances in the observation, action, and environment channels can substantially reduce closed-loop task success~\cite{wang2024vlatest,fei2025liberoplus,guo2025robustness}.

As illustrated in Figure~\ref{fig:motivation}, perturbed action trajectories can contain localized, large-magnitude deviations from nominal behavior. Such deviations can disrupt manipulation as the robot executes successive actions in a closed loop. Existing approaches primarily improve robustness through perturbation augmentation, robust post-training, or inference-time intervention~\cite{liu2025evavla,zhang2025robustvla,guarnizo2026restoring,fu2026stablevla,xie2026strongvla}. Introducing heterogeneous perturbations during continuous-action training affects both nominal behavior acquisition and residual supervision. Severe or compositional perturbations can make the nominal observation--action mapping difficult to learn early in training. Perturbations can also produce large training residuals. Under quadratic objectives such as mean squared error (MSE), the residual-space gradient grows linearly with the residual norm, so extreme errors may contribute disproportionately to policy updates.

We propose \textbf{CAPE-VLA}, a training framework that jointly regulates perturbation exposure and residual influence. Inspired by correntropy in information-theoretic learning, the \textbf{Action-Chunk Maximum Correntropy Criterion (AC-MCC)} applies a Gaussian-kernel penalty independently to the vector-valued training residual at each action-chunk position. The kernel assigns each position a weight determined by its own residual magnitude. Extreme errors receive reduced weights, while small errors retain approximately quadratic supervision. Unlike applying a single correntropy penalty to the entire action chunk, this position-wise formulation prevents extreme residuals at one position from reducing the correntropy weights at other positions. Building on prior robustness analyses of MCC regression losses~\cite{feng2015mcc,chen2017robustness,bako2018robustness}, we establish the local quadratic behavior and bounded, redescending influence of AC-MCC in residual space. \textbf{Structured Robust Curriculum Training (SRCT)} organizes training into clean behavior acquisition, perturbation adaptation, and clean-dominant recovery. The policy first learns nominal behavior from clean demonstrations, then adapts to individual perturbation channels before encountering cross-channel compositions. Recovery restores a clean-dominant distribution while retaining a small proportion of weak compositional perturbations.

As SRCT progressively introduces more complex perturbations, AC-MCC attenuates the influence of extreme residuals while retaining supervision at action-chunk positions with small residuals. The contribution of perturbed samples to optimization therefore depends on both their exposure probability and the residual-dependent weights assigned by AC-MCC. Through theoretical analysis, we establish that SRCT further regulates the bounded residual-gradient contributions of AC-MCC by adjusting perturbation exposure across training stages. This joint regulation limits extreme residual influence during perturbation adaptation and helps prevent perturbed supervision from excessively dominating the learning process during recovery, thereby supporting a balance between perturbation robustness and nominal task performance.

We evaluate CAPE-VLA on LIBERO~\cite{liu2023libero} under atomic, compositional, and held-out perturbations at multiple severity levels, together with clean-task evaluation. Experiments with Transformer, diffusion, and flow-matching policies assess the applicability of the correntropy objective across prediction targets. For Qwen-$\pi_0$, CAPE-VLA improves mean task success rate (TSR) from 33.3\% to 86.0\% under medium-severity atomic perturbations, from 39.9\% to 94.0\% under low-severity compositions, and from 59.3\% to 85.2\% under low-severity held-out perturbations, while maintaining a clean TSR of 96.8\%. Real-robot evaluation across four tasks and four perturbations yields an increase in mean TSR from 26.6\% to 65.6\%. Our main contributions are summarized as follows:

\begin{itemize}

\item We introduce AC-MCC to address the disproportionate influence of extreme residuals in continuous-action VLA learning. Unlike a single correntropy penalty over the entire action chunk, AC-MCC assigns separate residual-dependent weights to individual chunk positions, preventing extreme errors from suppressing the correntropy weights of other positions. We establish its local quadratic behavior and bounded, redescending residual influence.

\item We develop SRCT to reconcile perturbation adaptation with nominal performance preservation. SRCT progressively introduces atomic and compositional perturbations after clean behavior acquisition and retains weak cross-channel perturbations during clean-dominant recovery, enabling structured adaptation to heterogeneous perturbations.

\item We theoretically establish how SRCT regulates the bounded residual-gradient contributions of AC-MCC through perturbation exposure, jointly limiting perturbation dominance and facilitating a balance between perturbation robustness and nominal task performance.

\item We demonstrate improvements in clean-task performance with AC-MCC and atomic perturbation robustness with CAPE-VLA across Transformer, diffusion, and flow-matching policies. With Qwen-$\pi_0$, CAPE-VLA substantially improves robustness to atomic, compositional, and held-out perturbations while maintaining nominal task performance, and improves real-robot task success from 26.6\% to 65.6\%.

\end{itemize}
\section{Related Work}

\paragraph{\textbf{Robustness in Vision-Language-Action Models.}}

VLA models transfer visual-language knowledge and heterogeneous robot demonstrations to language-conditioned robotic control~\cite{bai2025towards,brohan2023rt1,zitkovich2023rt2,octo2024octo,kim2024openvla,black2025pi0,wang2026qwenvla}. Video-centric pretraining~\cite{li2024imitators,wu2024gr1,cheang2024gr2,luo2026deepvisionvla} and generative action modeling~\cite{liu2025rdt,wang2025univla,liu2025hybridvla} have expanded the scale of VLA learning. Structured spatial representations~\cite{qu2025spatialvla}, latent action abstractions~\cite{wang2025univla}, and instruction-guided or latent embodied reasoning~\cite{yang2025instructvla,bai2026lara,liu2026last0,yang2025vlaser} have improved generalization through richer representations and task reasoning. The robustness of continuous-action learning under deployment perturbations remains less explored.

Prior studies document substantial reductions in VLA task success under visual corruptions, viewpoint variations, action disturbances, and environmental changes~\cite{wang2024vlatest,liu2025evavla,fei2025liberoplus,guo2025robustness}. Methods for improving robustness include visual-input adaptation and representation enhancement~\cite{dey2025revla,heo2026anycamvla,jiang2026maskvla}, perturbation-based post-training, and inference-time restoration or intervention~\cite{li2025cronusvla,zhang2025robustvla,li2025simplevlarl,guarnizo2026restoring,fu2026stablevla,xie2026strongvla}. Information-theoretic objectives have also been used to reshape latent or action representations~\cite{bai2025latent,bai2026reshaping}. STRONG-VLA~\cite{xie2026strongvla} progressively increases the severity and probability of textual and visual perturbations before clean re-alignment. SRCT adopts staged adaptation for compositions involving observations, action outputs, and the environment, retaining weak compositions during recovery. The perturbation schedule is paired with a position-wise correntropy objective to regulate large training residuals.

\paragraph{\textbf{Information-Theoretic Objectives for Continuous-Action Learning.}}

Mean squared error (MSE) is widely used in continuous-action learning. Its squared-error penalty captures the second-order magnitude of prediction errors. Information-theoretic objectives capture additional properties of action and residual distributions. KL-divergence-based methods align downstream action latents with pretrained action distributions, and objectives based on mutual information or the information bottleneck suppress task-irrelevant information in policy representations~\cite{zhang2025align,bai2025latent,fu2026stablevla}.

At the policy-output level, trajectory-wise Minimum Error Entropy (MEE) regularizes the empirical action-error distribution through nonparametric entropy estimation, encouraging compact residual structures~\cite{bai2026reshaping}. The Maximum Correntropy Criterion (MCC) measures local similarity between predictions and targets through a kernel that reduces the influence of extreme errors~\cite{liu2007correntropy,feng2015mcc,chen2017robustness,bako2018robustness}. Our formulation evaluates correntropy separately at each action-chunk position, allowing the policy to learn from small residuals even when other positions in the same chunk contain outliers. Building on existing analyses of MCC-induced regression losses and estimator robustness to outliers~\cite{feng2015mcc,chen2017robustness,bako2018robustness}, we connect the bounded influence and loss of correntropy to perturbation exposure, establishing joint residual-gradient control and an objective-level characterization of perturbation adaptation and nominal performance preservation.
\begingroup
\setlength{\parskip}{3pt plus 1pt}
\setlength{\abovedisplayskip}{6pt plus 1pt minus 1pt}
\setlength{\belowdisplayskip}{6pt plus 1pt minus 1pt}
\setlength{\abovedisplayshortskip}{0pt plus 1pt}
\setlength{\belowdisplayshortskip}{4pt plus 1pt minus 1pt}
\section{Preliminaries}

\subsection{Continuous-Action VLA Behavior Cloning}

At environment timestep $t$, a language-conditioned policy receives $\mathbf{x}_t=(o_t,s_t,l)$, comprising visual observation $o_t$, optional proprioception $s_t$, and instruction $l$. The expert action chunk is $\mathbf A_t=[\mathbf a_{t,1},\ldots,\mathbf a_{t,K}]\in\mathbb R^{K\times D}$, where $K$ is the action horizon and $D$ is the action dimension. Direct regression predicts $\hat{\mathbf A}_t$; diffusion predicts the injected noise $\boldsymbol\epsilon$ from $\mathbf A_t^\tau=\alpha_\tau\mathbf A_t+\sigma_\tau\boldsymbol\epsilon$; and flow matching predicts the velocity $\mathbf u_t^\tau=\mathbf A_t-\mathbf Z$ along the linear path $\mathbf A_t^\tau=(1-\tau)\mathbf Z+\tau\mathbf A_t$. The corresponding position-wise residuals are
\begin{equation}
\begin{aligned}
\mathbf r_{t,k}^{\mathrm{reg}}
&=\hat{\mathbf a}_{t,k}-\mathbf a_{t,k},\\
\mathbf r_{t,k}^{\mathrm{diff}}
&=\epsilon_\theta(\mathbf A_t^\tau,\tau,\mathbf x_t)_k
-\boldsymbol\epsilon_{t,k},\\
\mathbf r_{t,k}^{\mathrm{FM}}
&=v_\theta(\mathbf A_t^\tau,\tau,\mathbf x_t)_k
-\mathbf u_{t,k}^\tau.
\end{aligned}
\end{equation}
Here, $\tau\in[0,1]$ denotes diffusion or interpolation time, and $\boldsymbol\epsilon$ and $\mathbf Z$ follow standard Gaussian distributions. Let $m\in\mathcal M=\{\mathrm{reg},\mathrm{diff},\mathrm{FM}\}$ denote the prediction formulation and $\boldsymbol\xi_m$ its random variables. In all three formulations, the gradient of the position-wise half-squared penalty equals the residual vector. Appendix~\ref{sec:supp_native_residuals} gives the unified quadratic objective and the inference procedures.

\subsection{Maximum Correntropy Criterion}

For a vector-valued residual $\mathbf r\in\mathbb R^D$, let $\mathbf e=\mathbf r/\sqrt D$ denote its dimension-normalized form. The Gaussian-kernel correntropy penalty is
\begin{equation}
\rho_\sigma(\mathbf{e})
=\left[
1-
\exp\left(
-\frac{\lVert\mathbf{e}\rVert_2^2}{2\sigma^2}
\right)
\right],
\qquad \sigma>0.
\end{equation}

The penalty is locally quadratic near zero and saturates at one as the residual norm increases. Its residual-space gradient vanishes for large residuals.

\begin{figure}[!t]
\centering
\includegraphics[width=\linewidth]{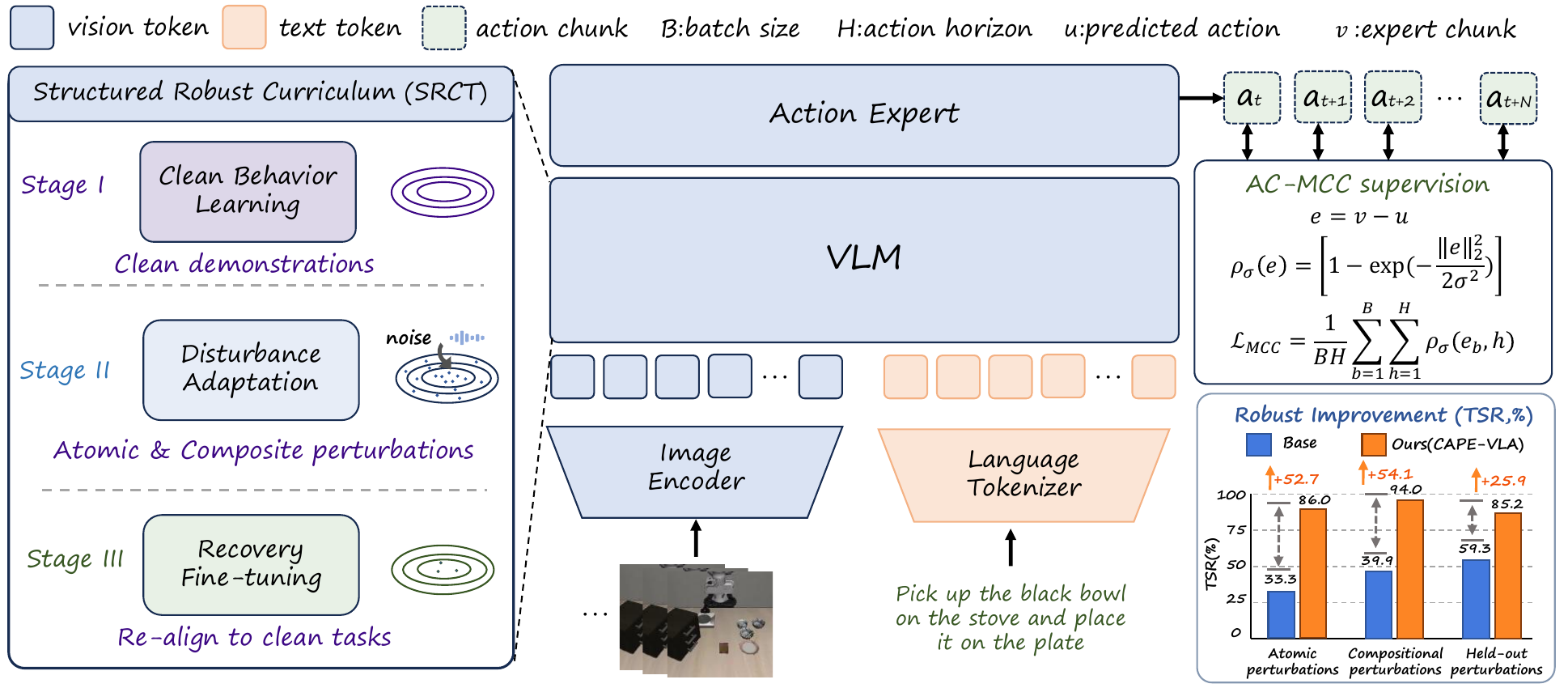}
\caption{Overview of CAPE-VLA. \textbf{Left:} SRCT progresses from clean behavior acquisition through atomic and compositional perturbation adaptation to clean-dominant recovery. \textbf{Middle:} the VLA policy maps visual observations and language instructions to action chunks. \textbf{Right:} AC-MCC applies separate correntropy weights to individual chunk positions, providing locally quadratic supervision and reducing the influence of large residuals.}
\label{fig:framework}
\end{figure}

\subsection{Multi-Source Perturbation}

We represent observation, action, and environment perturbations by $\delta=(\delta_{\mathrm{obs}},\delta_{\mathrm{act}},\delta_{\mathrm{env}})$. A configuration is \emph{atomic} when exactly one component is non-identity and \emph{compositional} when multiple channels are active. Let $\mathbf x_t^\delta$ denote the input under observation and environment perturbations. Action perturbations operate on the predicted chunk in normalized control space:
\begin{equation}
\overline{\mathbf A}_t^\delta
=\delta_{\mathrm{act}}\!\left(\pi_\theta(\mathbf x_t^\delta)\right).
\end{equation}
The demonstrated chunk $\mathbf A_t$ is the supervision target. For diffusion and flow matching, we reconstruct $\widehat{\mathbf A}_t$ from the predicted noise or velocity before computing the perturbed action residual $\delta_{\mathrm{act}}(\widehat{\mathbf A}_t)-\mathbf A_t$. Appendix~\ref{sec:supp_native_residuals} gives both reconstructions and the resulting gradient factors.

\section{Method}

\subsection{CAPE-VLA Overview}

Figure~\ref{fig:framework} illustrates how CAPE-VLA jointly regulates perturbation exposure and residual influence. At each curriculum stage, SRCT determines the distribution from which perturbation configurations are sampled. The selected operators determine the policy inputs and, when the action channel is active, the perturbed outputs. AC-MCC assigns residual-dependent weights at individual action-chunk positions, regulating the influence of the errors encountered under the stage-specific training distribution. At deployment, the trained policy follows its original inference procedure.

\Needspace{7\baselineskip}
\subsection{Action-Chunk Maximum Correntropy Criterion}

AC-MCC applies a dimension-normalized correntropy penalty to each action-chunk position. Let $\mathbf r_{b,t,k}^{(m)}\in\mathbb R^D$ denote the residual selected for formulation $m\in\mathcal M$, sample $b$, environment timestep $t$, and chunk position $k$. Section~\ref{sec:srct} specifies the selection rule. The training objective is
\begin{equation}
\mathcal L_{\mathrm{AC\text{-}MCC}}^{(m)}
=\mathbb E_{b,t,\boldsymbol\xi_m}\!\left[
\frac1K\sum_{k=1}^K
\rho_\sigma\!\left(\mathbf r_{b,t,k}^{(m)}/\sqrt D\right)
\right].
\end{equation}
The squared norm of $\mathbf r_{b,t,k}^{(m)}/\sqrt D$ equals the mean squared residual across the $D$ prediction dimensions.

Differentiating the penalty with respect to an individual residual yields
\begin{equation}
\nabla_{\mathbf r}\rho_\sigma(\mathbf r/\sqrt D)
=\exp\left(-\frac{\lVert\mathbf r\rVert_2^2}{2D\sigma^2}\right)
\frac{\mathbf r}{D\sigma^2}.
\end{equation}
The exponential factor weights the gradient of the scaled quadratic penalty $\lVert\mathbf r\rVert_2^2/(2D\sigma^2)$. This weight approaches one near zero and decreases with the residual norm, preserving the gradient direction at each position. Unlike a single correntropy penalty on the concatenated action chunk, AC-MCC prevents an extreme residual at one position from reducing the correntropy weights at other positions. The following propositions characterize the penalty's behavior for small residuals and its influence for large residuals, using the dimension-normalized residual $\mathbf e=\mathbf r/\sqrt D$.

\begin{proposition}[Local Quadratic Behavior]
\label{prop:local_consistency}
For fixed $\sigma>0$, as $\lVert\mathbf{e}\rVert_2\rightarrow0$,
\begin{equation}
\rho_\sigma(\mathbf{e})
=
\frac{1}{2\sigma^2}\lVert\mathbf{e}\rVert_2^2
-
\frac{1}{8\sigma^4}\lVert\mathbf{e}\rVert_2^4
+
O(\lVert\mathbf{e}\rVert_2^6).
\end{equation}
More precisely, the remainder has magnitude at most $\lVert\mathbf{e}\rVert_2^6/(48\sigma^6)$. The Hessian at the origin is $\nabla^2\rho_\sigma(\mathbf{0})=\mathbf I/\sigma^2$, and the Hessian is positive definite for $\lVert\mathbf{e}\rVert_2<\sigma$.
\end{proposition}

\begin{proposition}[Bounded and Redescending Influence]
\label{prop:bounded_influence}
The residual-space influence of the correntropy penalty satisfies
\begin{equation}
\left\lVert
\nabla_{\mathbf{e}}\rho_\sigma(\mathbf{e})
\right\rVert_2
\leq
\frac{e^{-1/2}}{\sigma},
\qquad
\lim_{\lVert\mathbf{e}\rVert_2\rightarrow\infty}
\left\lVert
\nabla_{\mathbf{e}}\rho_\sigma(\mathbf{e})
\right\rVert_2
=
0.
\end{equation}
Moreover, $\nabla_{\mathbf e}\rho_\sigma$ is globally Lipschitz continuous with constant $1/\sigma^2$.
\end{proposition}

Appendix~\ref{sec:supp_proofs} provides the proofs and further characterizes the position-wise weighting. Appendix~\ref{sec:supp_implementation} describes bandwidth selection.

\subsection{Structured Robust Curriculum Training}
\label{sec:srct}
SRCT regulates perturbation exposure by varying the sampling probability, active perturbation channels, and severity across training stages, while retaining the same AC-MCC objective. Appendix~\ref{sec:supp_srct} gives the batch formulation. For Qwen-$\pi_0$, samples with an active action channel use the residual $\delta_{\mathrm{act}}(\widehat{\mathbf A}_t)-\mathbf A_t$. All remaining samples use the native velocity residual, including clean examples and observation--environment compositions. MSE and AC-MCC share the residual selection rule derived in Appendix~\ref{sec:supp_flow_matching}. At curriculum step $j$, the perturbation configuration is sampled from
\begin{equation}
\mathcal P_j
=(1-p_j)\delta_{\mathrm{id}}
+p_j\!\left[(1-q_j)\mathcal P_j^{\mathrm{atomic}}+q_j\mathcal P_j^{\mathrm{comp}}\right],
\end{equation}
where $p_j$ controls perturbation frequency and $q_j$ controls the conditional probability of cross-channel composition.

\noindent\textbf{Stage I: Clean Behavior Acquisition.} Stage~I uses clean demonstrations with the identity perturbation $\delta_{\mathrm{id}}$ to learn the nominal mapping from observations and language instructions to expert actions.

\noindent\textbf{Stage II: Perturbation Adaptation.} Starting from the clean policy, Stage~II-P1 sets $p_j=1$ and $q_j=0$, activating one perturbation channel per example. Stage~II-P2 sets $p_j=q_j=1$ and introduces cross-channel compositions: two channels are active in 90\% of the examples and three in the remaining 10\%. Each active channel samples low, medium, or high severity uniformly.

\noindent\textbf{Stage III: Clean-Dominant Recovery.} Stage~III rebalances the training distribution toward clean demonstrations while retaining weak cross-channel perturbations:
\begin{equation}
\mathcal{P}_{\mathrm{rec}}
=
\lambda\,\delta_{\mathrm{id}}
+
(1-\lambda)\mathcal{P}_{\mathrm{weak}},
\qquad
\lambda=0.9.
\end{equation}
The perturbed $10\%$ of recovery examples use two channels with severity sampled uniformly from low and medium. Appendices~\ref{sec:supp_srct} and~\ref{sec:supp_config} detail the sampling schedule and how severity sets operator parameters.

\paragraph{Joint Exposure--Influence Control.}
SRCT regulates perturbation exposure, while AC-MCC assigns residual-dependent weights to individual action-chunk positions. For a fixed perturbation distribution $Q$, let $\mathcal R_0(\theta)$ and $\mathcal R_Q(\theta)$ denote the expected per-example AC-MCC losses on clean and perturbed data, respectively. At exposure probability $p$, the mixed training objective is
\begin{equation}
\mathcal R_{p,Q}(\theta)=(1-p)\mathcal R_0(\theta)+p\mathcal R_Q(\theta).
\end{equation}
The atomic--compositional mixture corresponds to $Q=(1-q)\mathcal P^{\mathrm{atomic}}+q\mathcal P^{\mathrm{comp}}$, while clean-dominant recovery corresponds to $p=1-\lambda$ and $Q=\mathcal P_{\mathrm{weak}}$. For a perturbed residual chunk $\mathbf R=(\mathbf r_1,\ldots,\mathbf r_K)$, write $\ell_\sigma(\mathbf R)=K^{-1}\sum_{k=1}^K\rho_\sigma(\mathbf r_k/\sqrt D)$ and $\ell_{\mathrm{quad},\sigma}(\mathbf R)=(2KD\sigma^2)^{-1}\sum_{k=1}^K\lVert\mathbf r_k\rVert_2^2$ for its AC-MCC loss and the corresponding scaled quadratic loss.

\begin{proposition}[Joint Exposure--Influence Control]
\label{prop:srct_mcc_stability}
For $p\in[0,1]$ and residual chunk $\mathbf R$, the exposure-weighted gradient at position $k$ satisfies
\begin{equation}
\begin{aligned}
\nabla_{\mathbf r_k}(p\ell_\sigma)
&=p w_\sigma(\mathbf r_k)\nabla_{\mathbf r_k}\ell_{\mathrm{quad},\sigma},\\
\lVert\nabla_{\mathbf r_k}(p\ell_\sigma)\rVert_2
&\leq\frac{pe^{-1/2}}{K\sqrt D\,\sigma}.
\end{aligned}
\label{eq:joint_gradient_bound}
\end{equation}
Here, $w_\sigma(\mathbf r_k)=\exp(-\lVert\mathbf r_k\rVert_2^2/(2D\sigma^2))$. For $0<p<1$ and parameters satisfying $\mathcal R_{p,Q}(\theta)\leq\mathcal R_{p,Q}(\theta_0)$,
\begin{equation}
\begin{aligned}
\mathcal R_0(\theta)-\mathcal R_0(\theta_0)
&\leq\frac{p}{1-p}\big[\mathcal R_Q(\theta_0)-\mathcal R_Q(\theta)\big]\\
&\leq\frac{p}{1-p}.
\end{aligned}
\label{eq:srct_mcc_stability}
\end{equation}
\end{proposition}

The joint factor $p w_\sigma(\mathbf r_k)$ integrates perturbation exposure with residual-dependent attenuation, providing a residual-independent gradient bound that exposure control alone cannot achieve under quadratic supervision. This coupling also constrains clean-risk degradation during recovery under the stated risk condition. Appendix~\ref{sec:supp_joint_stability} provides the proof.
\par
\endgroup
\section{Experiments}

\subsection{Simulation Experiments}

\paragraph{Benchmark.}

LIBERO comprises four suites, Spatial, Object, Goal, and Long, each containing ten tasks that assess spatial, object-centric, goal-conditioned, and long-horizon manipulation~\cite{liu2023libero}. We evaluate each task over 50 closed-loop episodes, yielding 500 episodes per suite. Task success rate (TSR) is reported as a percentage. We evaluate AC-MCC on a 20M Transformer~\cite{vaswani2017attention}, a 100M diffusion policy~\cite{chi2025diffusion}, and a 2B flow-matching Qwen-$\pi_0$ VLA~\cite{community2026starvla}.

\finding{1}{AC-MCC improves clean-task performance across three policy architectures.}
As shown in Table~\ref{tab:clean_scale}, replacing the native quadratic penalty with AC-MCC improves mean clean TSR from 50.2\% to 58.4\% for the Transformer, from 74.7\% to 82.3\% for the diffusion policy, and from 96.0\% to 97.2\% for Qwen-$\pi_0$ across three independent training seeds. The Transformer benefits most on Goal and Long, with gains of 12.4\% and 11.2\%, respectively; the diffusion policy achieves its largest gain on Goal, at 13.8\%.

\finding{2}{AC-MCC improves atomic robustness after clean training.}
The AC-MCC-only Qwen-$\pi_0$ policy is trained on clean demonstrations for 36{,}000 steps using native velocity residuals. As reported in Table~\ref{tab:acmcc_only}, mean TSR increases from 33.3\% to 55.4\% across the medium-severity atomic perturbations. The largest channel-level gain occurs under action perturbations, where mean TSR rises from 35.0\% to 68.7\%. All four action-noise operators benefit from AC-MCC, with particularly large improvements under Gaussian and uniform noise.

\begin{table}[t]
\centering
\begin{minipage}{\linewidth}
\captionsetup{position=top,skip=5pt}
\caption{TSR (\%) under medium-severity atomic perturbations. Entries give the baseline and AC-MCC-only scores, separated by a slash. Bold denotes the higher score.}
\label{tab:acmcc_only}
\centering
\small
\setlength{\tabcolsep}{1mm}
\begin{tabular*}{\linewidth}{@{\extracolsep{\fill}}llcccc@{}}
\toprule
Ch. & Perturbation & Spatial & Object & Goal & Long \\
\midrule
Obs. & Blur          & 62.8/\textbf{65.6} & 1.2/\textbf{2.0}   & 24.6/\textbf{42.8} & 0.0/\textbf{3.4} \\
& Rotation           & 67.4/\textbf{78.6} & 22.8/\textbf{63.4} & 36.0/\textbf{52.6} & 27.6/\textbf{36.4} \\
& Color jitter & 73.6/\textbf{82.0} & 42.4/\textbf{67.8} & 56.8/\textbf{66.2} & 36.2/\textbf{44.0} \\
& Image shift & 75.2/\textbf{82.6} & 14.8/\textbf{56.2} & 47.6/\textbf{54.8} & 23.0/\textbf{36.8} \\
Act. & Uniform       & 65.2/\textbf{83.4} & 53.0/\textbf{91.8} & 45.2/\textbf{78.0} & 22.8/\textbf{79.8} \\
& Salt-and-pepper       & 48.8/\textbf{72.2} & 26.2/\textbf{67.6} & 27.8/\textbf{36.2} & 13.6/\textbf{45.0} \\
& Gaussian          & 27.0/\textbf{60.0} & 14.0/\textbf{74.8} & 19.0/\textbf{52.4} & 5.2/\textbf{43.4} \\
& Impulse           & 60.4/\textbf{77.0} & 55.2/\textbf{93.0} & 44.6/\textbf{73.4} & 31.8/\textbf{71.2} \\
Env. & Shadow        & 55.2/\textbf{58.4} & 12.8/\textbf{73.4} & 49.0/\textbf{52.8} & 8.6/\textbf{10.2} \\
& Object occl.       & 15.0/\textbf{25.0} & 8.4/\textbf{47.2}  & \textbf{12.8}/10.6 & 0.0/\textbf{2.2} \\
\bottomrule
\end{tabular*}
\end{minipage}
\end{table}

\begin{table}[H]
\centering
\begin{minipage}{\linewidth}
\captionsetup{position=top,skip=5pt}
\caption{Clean TSR (\%, mean $\pm$ standard deviation) across three independent training seeds. Avg. reports the mean and standard deviation of the per-seed TSR averaged over the four LIBERO suites. Bold denotes the higher mean for each backbone and column.}
\label{tab:clean_scale}
\centering
\small
\setlength{\tabcolsep}{5pt}
\begin{tabular*}{\linewidth}{@{\extracolsep{\fill}}llccccc@{}}
\toprule
Params. & Method & Spatial & Object & Goal & Long & Avg. \\
\midrule
\multirow{2}{*}{20M}
& Transformer~\cite{vaswani2017attention} & $72.6\mathord{\pm}6.0$ & $52.8\mathord{\pm}8.4$ & $58.4\mathord{\pm}9.2$ & $17.0\mathord{\pm}4.6$ & $50.2\mathord{\pm}6.8$ \\
& $+$ AC-MCC & $\mathbf{78.2}\mathord{\pm}6.4$ & $\mathbf{56.4}\mathord{\pm}5.4$ & $\mathbf{70.8}\mathord{\pm}8.0$ & $\mathbf{28.2}\mathord{\pm}5.2$ & $\mathbf{58.4}\mathord{\pm}5.1$ \\
\cmidrule(lr){1-7}
\multirow{2}{*}{100M}
& Diffusion Policy~\cite{chi2025diffusion} & $71.2\mathord{\pm}4.4$ & $86.4\mathord{\pm}5.2$ & $69.8\mathord{\pm}6.0$ & $71.4\mathord{\pm}3.6$ & $74.7\mathord{\pm}4.4$ \\
& $+$ AC-MCC & $\mathbf{80.0}\mathord{\pm}3.6$ & $\mathbf{90.6}\mathord{\pm}3.4$ & $\mathbf{83.6}\mathord{\pm}6.2$ & $\mathbf{75.0}\mathord{\pm}5.0$ & $\mathbf{82.3}\mathord{\pm}3.8$ \\
\cmidrule(lr){1-7}
\multirow{2}{*}{2B}
& Qwen-$\pi_0$~\cite{community2026starvla}& $95.0\mathord{\pm}2.2$ & $97.8\mathord{\pm}1.0$ & $96.4\mathord{\pm}0.6$ & $94.8\mathord{\pm}0.4$ & $96.0\mathord{\pm}0.8$ \\
& $+$ AC-MCC & $\mathbf{96.8}\mathord{\pm}1.0$ & $\mathbf{99.4}\mathord{\pm}0.4$ & $\mathbf{97.2}\mathord{\pm}0.2$ & $\mathbf{95.4}\mathord{\pm}0.6$ & $\mathbf{97.2}\mathord{\pm}0.4$ \\
\bottomrule
\end{tabular*}
\end{minipage}
\end{table}

\paragraph{Perturbation protocol.}

The Qwen-$\pi_0$ curriculum uses ten perturbation operators across three channels. Observation perturbations include Gaussian blur, rotation, color jitter, and image shift; action perturbations include uniform, salt-and-pepper, Gaussian, and impulse noise; and environment perturbations include shadow and object occlusion. We evaluate the ten atomic perturbations at medium severity and the cross-channel compositions at low severity. Held-out evaluation covers partial exposure, observation salt-and-pepper noise, calibration bias, constant action offsets, light direction, and light intensity, all at low severity. The operator configurations are detailed in Appendix~\ref{sec:supp_config}. Mean TSR under a set of perturbations is computed with equal weight across the four suites and the evaluated conditions. TSR gains and declines are reported as absolute differences.

The atomic-perturbation experiments assess CAPE-VLA across the three backbones. The Transformer and diffusion policy are evaluated at low perturbation severity. The compositional, held-out, severity, and curriculum ablation experiments use Qwen-$\pi_0$. Appendix~\ref{sec:supp_implementation} provides the model and training configurations.

\textbf{Cross-architecture robustness.} Under low-severity atomic perturbations, CAPE-VLA raises the Transformer's TSR from $30.7\pm6.3$\% to $52.4\pm4.9$\% and the diffusion policy's TSR from $60.9\pm8.5$\% to $76.3\pm5.4$\%. Both policies improve in mean TSR and exhibit lower reported standard deviations.

Table~\ref{tab:robust_objectives} compares AC-MCC with six alternative robust objectives using the same training settings.

\begin{table}[H]
\centering
\begin{minipage}{\linewidth}
\captionsetup{position=top,skip=5pt}
\caption{Clean and atomic TSR (\%) for different robust objectives. Atomic TSR is averaged over evaluation conditions. C-M, G-M, and T-B denote clipped MSE, Geman--McClure, and Tukey biweight. Bold denotes the highest score in each row.}
\label{tab:robust_objectives}
\centering
\small
\setlength{\tabcolsep}{2.3pt}
\begin{tabular*}{\linewidth}{@{\extracolsep{\fill}}lccccccc@{}}
\toprule
TSR & $L_1$ & Huber & C-M & G-M & T-B & MEE & AC-MCC \\
\midrule
Clean  & 95.8 & 96.6 & 95.2 & 96.3 & 95.7 & 64.2 & \textbf{97.2} \\
Atomic & 50.4 & 42.5 & 48.5 & 44.8 & 43.4 & 32.1 & \textbf{55.4} \\
\bottomrule
\end{tabular*}
\end{minipage}
\end{table}

AC-MCC achieves the highest clean TSR of 97.2\% and atomic TSR of 55.4\%. The atomic TSRs of $L_1$ and MEE are 50.4\% and 32.1\%, respectively. Among the other objectives, Huber achieves the highest clean TSR of 96.6\%, while its atomic TSR reaches 42.5\%.

\finding{3}{CAPE-VLA improves robustness across all three perturbation channels.}
Across the medium-severity atomic perturbations in Table~\ref{tab:rift_single}, CAPE-VLA raises mean TSR from 33.3\% to 86.0\%, improving on the 55.4\% achieved by AC-MCC alone.

\begin{table}[H]
\centering
\begin{minipage}{\linewidth}
\captionsetup{position=top,skip=5pt}
\caption{TSR (\%) under medium-severity atomic perturbations. Entries give the baseline and CAPE-VLA scores, separated by a slash. Bold denotes the higher score.}
\label{tab:rift_single}
\centering
\small
\setlength{\tabcolsep}{1mm}
\begin{tabular*}{\linewidth}{@{\extracolsep{\fill}}llcccc@{}}
\toprule
Ch. & Perturbation & Spatial & Object & Goal & Long \\
\midrule
Obs. & Blur          & 62.8/\textbf{95.6} & 1.2/\textbf{98.2}  & 24.6/\textbf{96.6} & 0.0/\textbf{93.0} \\
& Rotation           & 67.4/\textbf{96.2} & 22.8/\textbf{99.8} & 36.0/\textbf{98.0} & 27.6/\textbf{96.2} \\
& Color jitter       & 73.6/\textbf{94.8} & 42.4/\textbf{98.6} & 56.8/\textbf{96.8} & 36.2/\textbf{92.0} \\
& Image shift & 75.2/\textbf{92.8} & 14.8/\textbf{94.6} & 47.6/\textbf{93.0} & 23.0/\textbf{90.8} \\
Act. & Uniform        & 65.2/\textbf{89.2} & 53.0/\textbf{92.4} & 45.2/\textbf{80.0} & 22.8/\textbf{81.6} \\
& Salt-and-pepper        & 48.8/\textbf{74.6} & 26.2/\textbf{73.4} & 27.8/\textbf{44.8} & 13.6/\textbf{46.4} \\
& Gaussian           & 27.0/\textbf{57.4} & 14.0/\textbf{75.0} & 19.0/\textbf{57.0} & 5.2/\textbf{50.0} \\
& Impulse            & 60.4/\textbf{79.6} & 55.2/\textbf{93.0} & 44.6/\textbf{82.4} & 31.8/\textbf{77.2} \\
Env. & Shadow         & 55.2/\textbf{94.4} & 12.8/\textbf{99.6} & 49.0/\textbf{97.0} & 8.6/\textbf{93.2} \\
& Object occl.       & 15.0/\textbf{95.0} & 8.4/\textbf{99.8}  & 12.8/\textbf{94.4} & 0.0/\textbf{85.0} \\
\bottomrule
\end{tabular*}
\end{minipage}
\end{table}

The observation and environment channels benefit most from perturbation training. Their mean TSRs rise from 52.2\% to 95.4\% and from 35.0\% to 94.8\%, respectively, compared with AC-MCC alone. Action-channel TSR increases from 68.7\% to 72.1\%. Object occlusion shows a large gain in all four suites, including Long, where the clean-training baseline succeeds in none of the trials and CAPE-VLA reaches 85.0\%.

\begin{wrapfigure}[18]{r}{0.48\linewidth}
    \centering
    \includegraphics[width=\linewidth]{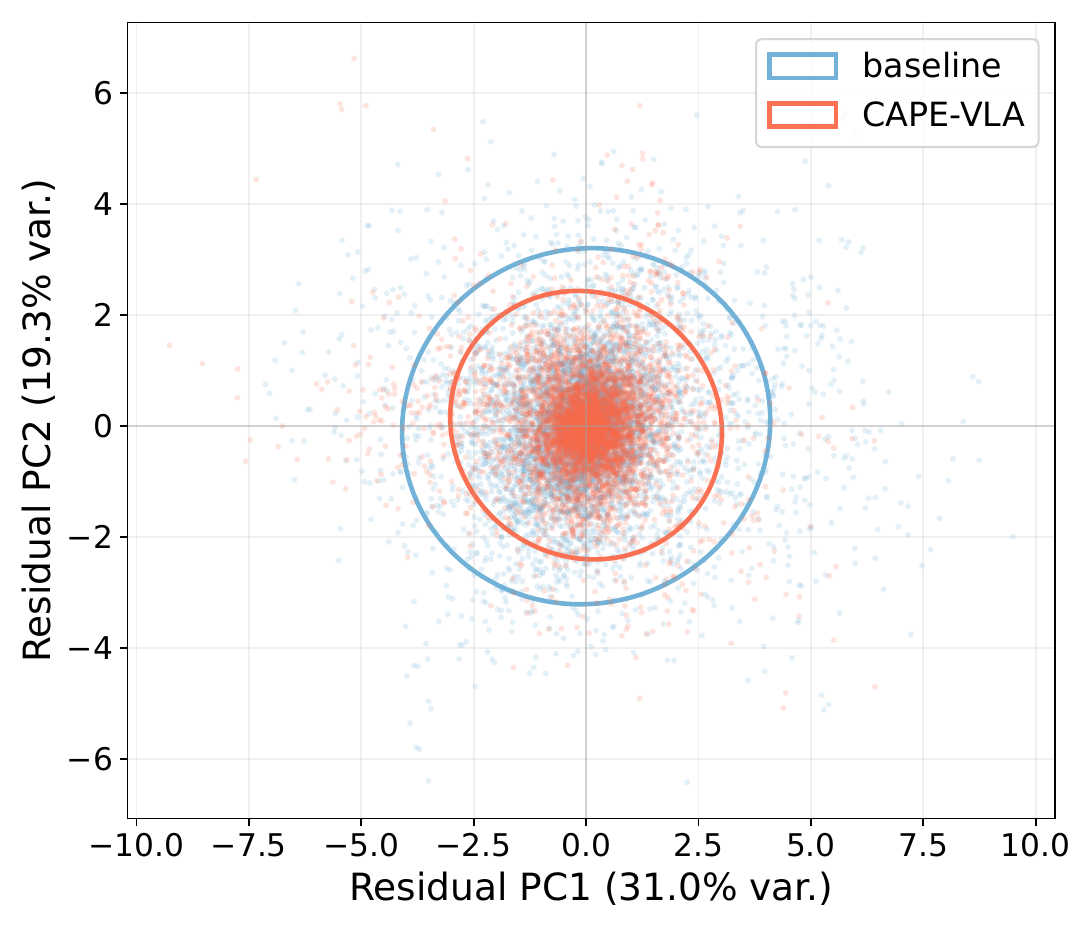}
    \captionsetup{hypcap=false}
    \caption{Action-residual distributions of the baseline and CAPE-VLA under visual perturbations.}
    \label{fig:visual_residual_pca}
\end{wrapfigure}

\textbf{Action residuals under visual perturbations.}
The first two principal components in Figure~\ref{fig:visual_residual_pca} account for 50.3\% of the residual variance. The baseline contours extend over a broader region in both directions, and the CAPE-VLA residuals are more concentrated near the origin. Appendix~\ref{sec:supp_additional_simulation} compares each policy's action distributions under matched clean and perturbed conditions. The visual perturbations shift and broaden the baseline marginals. The CAPE-VLA marginals show smaller changes from the corresponding clean distributions, consistent with the concentration seen in the projection. Table~\ref{tab:rift_single} gives the associated task-level results. Under image shift, TSR rises from 14.8\% to 94.6\% in Object and from 23.0\% to 90.8\% in Long.

\noindent\textbf{Robustness across severity levels.}
The severity sweep in Appendix~\ref{sec:supp_additional_simulation} evaluates the four observation perturbations at their three training severity levels. At high severity, mean TSR reaches 95.4\% for blur, 95.6\% for rotation, 94.9\% for color jitter, and 91.0\% for image shift. Image shift is the most sensitive to increasing severity, with mean TSR declining by 4.6\% from low to high severity. At high severity, the Long suite attains 87.8\%, the lowest TSR among the four suites.

\finding{4}{CAPE-VLA improves execution under cross-channel perturbations.}
CAPE-VLA achieves a mean TSR of 94.0\% across the seven low-severity compositions in Table~\ref{tab:compositional}, compared with 39.9\% for the baseline. The two compositions involving all three channels are particularly challenging for the baseline, whose mean TSR falls to 15.9\%. CAPE-VLA reaches 93.7\% under these compositions. In the Long suite, the baseline scores 0.0\% under blur, Gaussian action noise, and shadow, and 1.4\% under rotation, impulse noise, and object occlusion. CAPE-VLA reaches 88.8\% and 91.2\%, respectively. Across the seven compositions, Long remains the most challenging suite. Its lowest CAPE-VLA TSR is 84.0\% under combined salt-and-pepper action noise and occlusion.

\finding{5}{Generalization is stronger under held-out visual and lighting perturbations.}

\begin{table}[H]
\centering
\begin{minipage}{\linewidth}
\captionsetup{position=top,skip=5pt}
\caption{TSR (\%) under seven low-severity compositional perturbations. Each entry gives the baseline and CAPE-VLA scores, separated by a slash. Bold denotes the higher score. O, A, and E denote observation, action, and environment channels; All activates all three. BL, CJ, and RT denote blur, color jitter, and rotation; GN, IN, SP, and UN denote Gaussian, impulse, salt-and-pepper, and uniform action noise; OC and SH denote object occlusion and shadow.}
\label{tab:compositional}
\centering
\small
\setlength{\tabcolsep}{1mm}
\renewcommand{\arraystretch}{1.13}
\begin{tabular*}{\linewidth}{@{\extracolsep{\fill}}llcccc@{}}
\toprule
Ch. & Pert. set & Spatial & Object & Goal & Long \\
\midrule
O+A & BL+GN       & 86.8/\textbf{92.8} & 64.6/\textbf{97.8} & 75.4/\textbf{93.0} & 38.6/\textbf{86.4} \\
O+E & CJ+OC       & 56.0/\textbf{96.6} & 22.0/\textbf{99.2} & 22.2/\textbf{94.8} & 3.6/\textbf{89.0} \\
O+E & RT+SH       & 62.4/\textbf{97.2} & 19.8/\textbf{100.0} & 35.2/\textbf{97.6} & 19.8/\textbf{94.6} \\
A+E & SP+OC       & 76.6/\textbf{95.6} & 47.4/\textbf{97.6} & 30.6/\textbf{87.8} & 15.2/\textbf{84.0} \\
A+E & UN+SH       & 90.6/\textbf{94.2} & 83.2/\textbf{98.6} & 79.8/\textbf{93.6} & 60.0/\textbf{92.0} \\
All & BL+GN+SH    & 23.0/\textbf{94.6} & 0.2/\textbf{97.4} & 17.2/\textbf{89.8} & 0.0/\textbf{88.8} \\
All & RT+IN+OC    & 50.4/\textbf{96.8} & 19.0/\textbf{98.2} & 15.8/\textbf{92.4} & 1.4/\textbf{91.2} \\
\bottomrule
\end{tabular*}
\end{minipage}
\end{table}

\begin{table}[H]
\centering
\begin{minipage}{\linewidth}
\captionsetup{position=top,skip=5pt}
\caption{TSR (\%) under six low-severity held-out perturbations. Each entry gives the baseline and CAPE-VLA scores, separated by a slash. Bold denotes the higher score.}
\label{tab:heldout}
\centering
\small
\setlength{\tabcolsep}{1mm}
\renewcommand{\arraystretch}{1.13}
\begin{tabular*}{\linewidth}{@{\extracolsep{\fill}}llcccc@{}}
\toprule
Ch. & Perturbation & Spatial & Object & Goal & Long \\
\midrule
Obs. & Partial exposure & 74.6/\textbf{94.4} & 16.6/\textbf{98.8} & 50.6/\textbf{95.6} & 16.4/\textbf{80.0} \\
& Salt-and-pepper          & 51.0/\textbf{95.6} & 1.0/\textbf{98.6}  & 16.0/\textbf{96.8} & 0.2/\textbf{82.0} \\
Act. & Calibration bias & \textbf{54.8}/51.6 & 70.6/\textbf{74.8} & 46.0/\textbf{52.8} & 47.0/\textbf{48.8} \\
& Constant offset      & \textbf{85.0}/84.4 & 86.4/\textbf{88.2} & 66.8/\textbf{72.2} & 57.8/\textbf{62.6} \\
Env. & Light direction & 88.6/\textbf{95.4} & 84.2/\textbf{99.4} & 88.8/\textbf{95.4} & 64.2/\textbf{92.8} \\
& Light intensity      & 93.4/\textbf{94.8} & 98.2/\textbf{99.8} & 87.2/\textbf{97.0} & 78.8/\textbf{92.2} \\
\bottomrule
\end{tabular*}
\end{minipage}
\end{table}

Under the six low-severity held-out perturbations in Table~\ref{tab:heldout}, CAPE-VLA raises mean TSR from 59.3\% to 85.2\%. Partial exposure and observation salt-and-pepper noise show the largest gains, with mean TSR increasing from 28.3\% to 92.7\%. Changes in light direction and intensity yield a mean TSR of 95.9\%, up from 85.4\%. For calibration bias and constant action offsets, the corresponding improvement is from 64.3\% to 66.9\%. The smaller gains under these two operators indicate continued sensitivity to persistent control errors.

\finding{6}{CAPE-VLA leads competing methods on nine of ten atomic perturbations.}

\begin{figure}[H]
    \centering
    \includegraphics[width=0.75\linewidth]{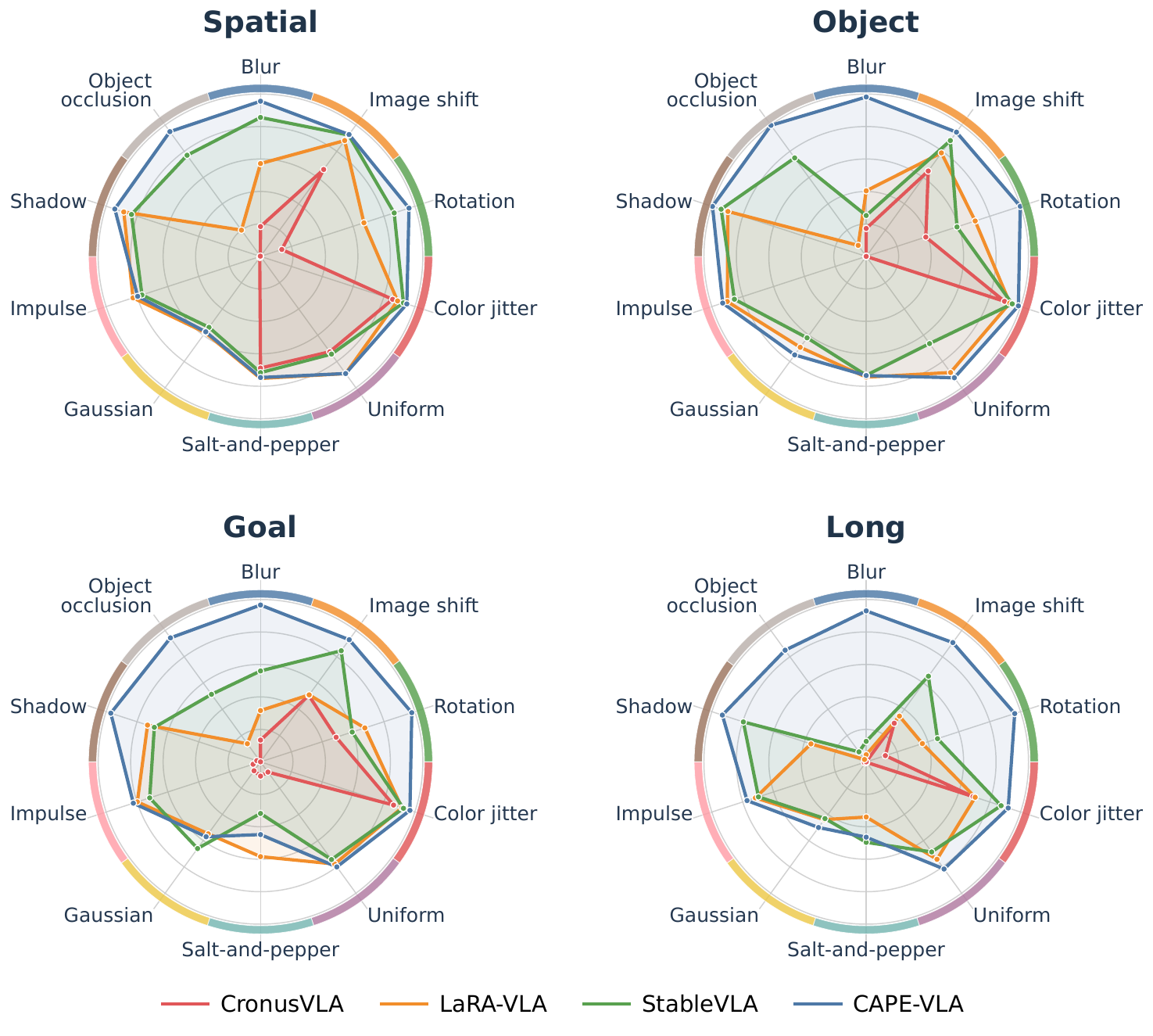}
    \caption{Task success rate under ten medium-severity perturbations on the four LIBERO suites. The grid circles are spaced 20\% points apart.}
    \label{fig:robust_compare_radar}
\end{figure}

Figure~\ref{fig:robust_compare_radar} compares suite-level robustness profiles, and Appendix~\ref{sec:supp_robust_comparison} reports the perturbation-wise TSRs of CAPE-VLA, CronusVLA~\cite{li2025cronusvla}, LaRA-VLA~\cite{bai2026lara}, and StableVLA~\cite{fu2026stablevla}. Over the ten medium-severity atomic perturbations, mean TSR is 86.0\% for CAPE-VLA and 67.6\% for StableVLA, the strongest competing method on average. CAPE-VLA leads on all four observation perturbations, both environment perturbations, and three action perturbations. Under salt-and-pepper action noise, LaRA-VLA leads with 60.5\%, followed by CAPE-VLA with 59.8\%. The largest margins over the best competing score occur under blur (51.0\% points), object occlusion (40.8\% points), and rotation (34.8\% points). Gaussian and salt-and-pepper action noise yield the lowest TSRs for CAPE-VLA.

\begin{wrapfigure}[20]{r}{0.48\linewidth}
    \centering
    \includegraphics[width=\linewidth]{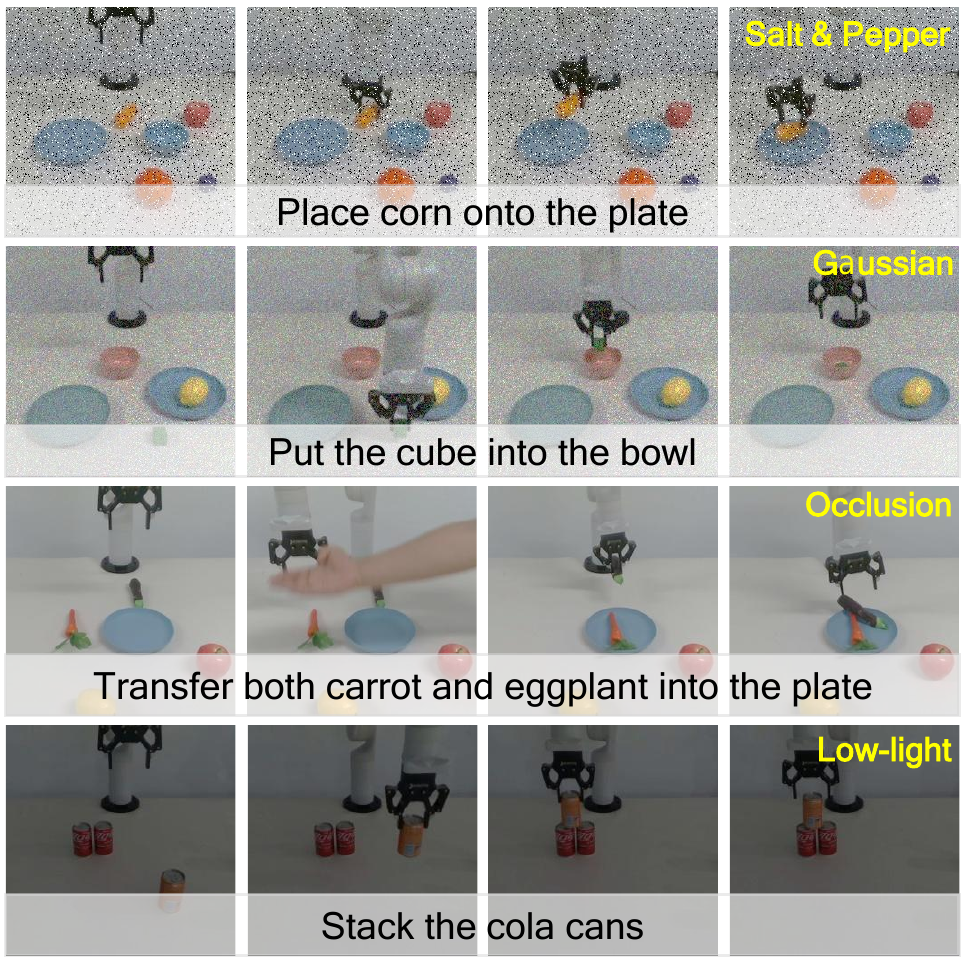}
    \captionsetup{hypcap=false}
    \caption{Representative CAPE-VLA rollouts under salt-and-pepper noise, Gaussian noise, object occlusion, and low illumination.}
    \label{fig:real_world_rollouts}
\end{wrapfigure}

\finding{7}{CAPE-VLA improves real-robot task success under deployment perturbations.}
Across the four tasks and four perturbations, CAPE-VLA raises overall TSR from 26.6\% to 65.6\%. Appendix~\ref{sec:supp_real_world} reports gains in all 16 task--perturbation pairs, including the tasks that require successive manipulation of multiple objects. Each row of Figure~\ref{fig:real_world_rollouts} shows frames from a representative closed-loop execution. The first two rows show single-object placement under image noise. The third and fourth rows show successive object transfers under occlusion and can stacking under low illumination. Under Gaussian noise, TSR for the cube task increases from 33.3\% to 91.7\%. Under occlusion, TSR for transferring the vegetables increases from 25.0\% to 58.3\%. Figure~\ref{fig:supp_real_world} reports the full breakdown.

\begin{figure}[H]
    \centering
    \includegraphics[width=0.60\linewidth]{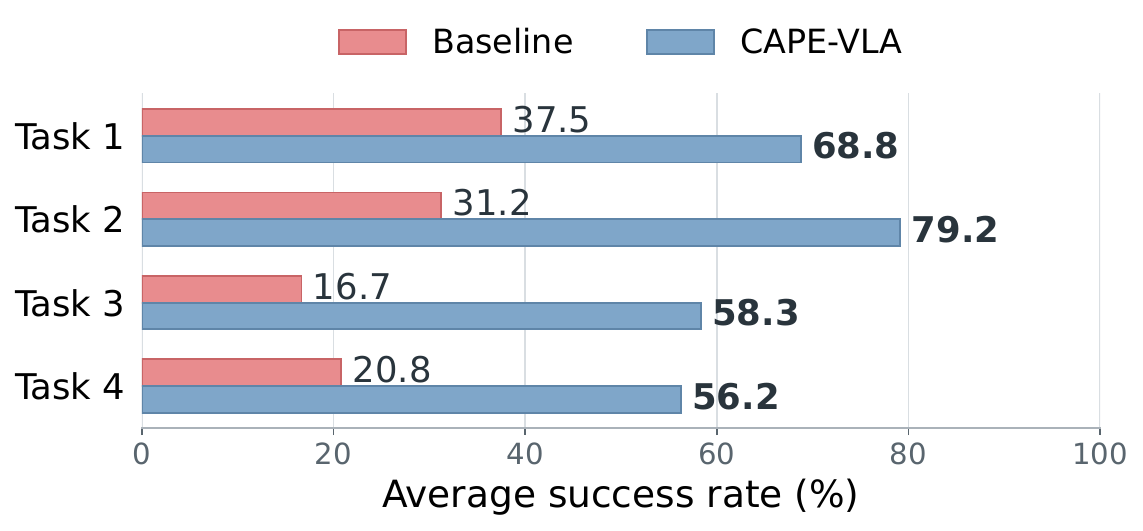}
    \caption{Real-world task-wise TSR (\%). Each task score aggregates 48 rollouts across four perturbations per method.}
    \label{fig:real_world_task_average}
\end{figure}

\noindent Figure~\ref{fig:real_world_task_average} shows gains on all four tasks. Putting the cube into the bowl shows the largest gain, from 31.2\% to 79.2\%. On the two tasks that require handling multiple objects, TSR rises from 16.7\% to 58.3\% for transferring the vegetables and from 20.8\% to 56.2\% for stacking the cans.

\subsection{Real-World Experiments}

We use a Kinova Gen3 arm equipped with a Robotiq 2F-85 gripper and an OmniVision OV5640 RGB camera. The two single-object tasks are placing corn onto a plate and putting a cube into a bowl. The other two tasks require successive manipulation of multiple objects: transferring carrot and eggplant onto a plate and stacking cola cans. Each task has 100 expert demonstrations recorded at 15~Hz. At deployment, we test each task under salt-and-pepper noise, Gaussian noise, object occlusion, and low illumination. Each task--perturbation pair has 12 physical rollouts, giving 192 rollouts per method. Both methods use the same fine-tuning budget, as detailed in Appendix~\ref{sec:supp_implementation}.

\subsection{Ablation and Further Analysis}

\noindent\textbf{Effects of AC-MCC and curriculum scheduling.} Table~\ref{tab:curriculum_ablation} compares the complete training schedules of unordered augmentation and SRCT with MSE and AC-MCC, using the same perturbation operators, severity settings, and number of training updates. With MSE, SRCT raises clean TSR from 93.9\% to 95.3\% and perturbed TSR from 81.2\% to 84.4\% . With AC-MCC, it raises clean TSR from 95.1\% to 96.8\% and perturbed TSR from 84.5\% to 86.0\%. Under SRCT, replacing MSE with AC-MCC further raises clean and perturbed TSR by 1.5\% and 1.6\% points, respectively. The SRCT--AC-MCC combination achieves the highest scores in both columns.

\begin{table}[H]
\centering
\begin{minipage}{0.72\linewidth}
\captionsetup{position=top,skip=5pt}
\caption{Clean and perturbed TSR (\%) for different training schedules and loss functions. Bold denotes the highest score in each column.}
\label{tab:curriculum_ablation}
\centering
\small
\setlength{\tabcolsep}{4pt}
\begin{tabular*}{\linewidth}{@{\extracolsep{\fill}}llrr@{}}
\toprule
Curriculum & Loss & Clean & Perturbed \\
\midrule
Unordered & MSE    & 93.9 & 81.2 \\
                & AC-MCC & 95.1 & 84.5 \\
\midrule
SRCT      & MSE    & 95.3 & 84.4 \\
                & AC-MCC & \textbf{96.8} & \textbf{86.0} \\
\bottomrule
\end{tabular*}
\end{minipage}
\end{table}

\finding{8}{Clean-dominant recovery raises clean TSR.}
As reported in Table~\ref{tab:clean_stage_results}, clean-dominant recovery increases mean clean TSR from 95.2\% to 96.8\%, with gains of 3.0\% points in both Goal and Long. The stage-wise robustness evaluation in Appendix~\ref{sec:supp_additional_simulation} shows that mean atomic TSR changes only slightly, from 86.2\% to 86.0\% across the ten medium-severity conditions. The largest loss during recovery occurs under action salt-and-pepper noise, with a decrease of 14.4\% points in mean TSR. Observation and environment robustness improve during the same stage.

\begin{table}[H]
\centering
\begin{minipage}{0.72\linewidth}
\captionsetup{position=top,skip=5pt}
\caption{Clean TSR (\%) after each SRCT stage: clean behavior acquisition, perturbation adaptation, and clean-dominant recovery. Bold denotes the highest score in each row.}
\label{tab:clean_stage_results}
\centering
\small
\setlength{\tabcolsep}{4pt}
\begin{tabular*}{\linewidth}{@{\extracolsep{\fill}}lccc@{}}
\toprule
LIBERO Suite & Stage I & Stage II & Stage III \\
\midrule
Spatial & 90.6 & \textbf{96.0} & 95.8 \\
Object  & 98.4 & 99.0 & \textbf{99.6} \\
Goal    & 94.8 & 94.2 & \textbf{97.2} \\
Long    & 90.2 & 91.4 & \textbf{94.4} \\
\midrule
Average & 93.5 & 95.2 & \textbf{96.8} \\
\bottomrule
\end{tabular*}
\end{minipage}
\end{table}

\section{Conclusion}

In this work, we propose CAPE-VLA, a robust training framework that jointly regulates perturbation exposure and residual influence for continuous-action VLA models. AC-MCC attenuates the influence of extreme residuals through position-wise correntropy supervision while preserving approximately quadratic supervision for small residuals. SRCT progressively introduces atomic and compositional perturbations after clean behavior acquisition, followed by clean-dominant recovery. Our theoretical analysis establishes that SRCT further regulates AC-MCC’s bounded residual-gradient contributions via stage-wise perturbation exposure adjustment. This joint regulation limits extreme residual influence during adaptation and prevents perturbed supervision from dominating recovery, balancing perturbation robustness and nominal task performance. Experiments across Transformer, diffusion, and flow-matching policies demonstrate the effectiveness of AC-MCC in improving clean-task performance and CAPE-VLA in enhancing atomic perturbation robustness. With Qwen-$\pi_0$, CAPE-VLA further improves robustness to cross-channel compositions and held-out perturbations, particularly visual corruptions and lighting changes. Real-robot experiments demonstrate improved closed-loop task success under deployment perturbations. Persistent control errors, including calibration bias and constant action offsets, remain challenging. CAPE-VLA achieves these improvements through modifications to the training objective and perturbation schedule, without changing the inference-time architecture or procedure.
\FloatBarrier

\bibliographystyle{unsrtnat}
\bibliography{paper}

\Needspace{12\baselineskip}
\beginappendix
\renewcommand{\thefigure}{S\arabic{figure}}
\renewcommand{\thetable}{S\arabic{table}}
\renewcommand{\theHfigure}{supp.\arabic{figure}}
\renewcommand{\theHtable}{supp.\arabic{table}}
\setcounter{figure}{0}
\setcounter{table}{0}

\section{Proofs of the Theoretical Results}
\label{sec:supp_proofs}

We analyze the Gaussian correntropy penalty at an individual action-chunk position for fixed $\sigma>0$. Let $\mathbf r\in\mathbb R^D$ be the selected training residual and $\mathbf e=\mathbf r/\sqrt D$ its dimension-normalized form, so that $\lVert\mathbf e\rVert_2^2$ is the mean squared residual across prediction dimensions.

\subsection{Proof of Local Quadratic Behavior}

\noindent\textit{Proof.} For $\mathbf e\in\mathbb R^D$, define
\begin{equation}
u=\frac{\lVert\mathbf e\rVert_2^2}{2\sigma^2}.
\end{equation}
Taylor's theorem applied to $f(u)=1-e^{-u}$ at zero gives
\begin{equation}
f(u)=u-\frac{u^2}{2}+\frac{e^{-\xi}}{6}u^3,
\qquad \xi\in(0,u),
\end{equation}
for $u>0$, with the identity extending continuously to $u=0$. Consequently,
\begin{align}
\rho_\sigma(\mathbf e)
&=\frac{1}{2\sigma^2}\lVert\mathbf e\rVert_2^2
-\frac{1}{8\sigma^4}\lVert\mathbf e\rVert_2^4+R_6(\mathbf e),\\
|R_6(\mathbf e)|
&\leq \frac{u^3}{6}
=\frac{\lVert\mathbf e\rVert_2^6}{48\sigma^6}.
\end{align}
This proves the stated expansion with an explicit remainder and identifies the bandwidth-dependent local quadratic scale.

Differentiating the correntropy penalty gives
\begin{equation}
\nabla_{\mathbf e}\rho_\sigma(\mathbf e)
=\frac{\mathbf e}{\sigma^2}e^{-u},\qquad
\nabla^2_{\mathbf e}\rho_\sigma(\mathbf e)
=e^{-u}\left(\frac{\mathbf I}{\sigma^2}
-\frac{\mathbf e\mathbf e^{\mathsf T}}{\sigma^4}\right).
\label{eq:mcc_gradient_hessian}
\end{equation}
For $\mathbf e\neq\mathbf0$, the Hessian eigenvalue in directions orthogonal to $\mathbf e$ is $e^{-u}/\sigma^2$, while the eigenvalue in the radial direction is $e^{-u}(1-\lVert\mathbf e\rVert_2^2/\sigma^2)/\sigma^2$. At zero, every eigenvalue is $1/\sigma^2$. Thus the Hessian is positive definite for $\lVert\mathbf e\rVert_2<\sigma$, establishing strict convexity of the penalty in this residual region.

For $u\leq 1/2$ (equivalently, $\lVert\mathbf e\rVert_2\leq\sigma$), $u-u^2/2\leq 1-e^{-u}\leq u$ and $u-u^2/2\geq 3u/4$. Hence
\begin{equation}
\frac{3}{8\sigma^2}\lVert\mathbf e\rVert_2^2
\leq \rho_\sigma(\mathbf e)
\leq \frac{1}{2\sigma^2}\lVert\mathbf e\rVert_2^2,
\qquad \lVert\mathbf e\rVert_2\leq\sigma.
\end{equation}
For $\mathbf e=\mathbf r/\sqrt D$, this region is $\lVert\mathbf r\rVert_2\leq\sqrt D\,\sigma$, and the Hessian in raw residual coordinates at zero is $\mathbf I/(D\sigma^2)$. \hfill$\square$

\subsection{Proof of Bounded and Redescending Influence}

\noindent\textit{Proof.} Let $r=\lVert\mathbf e\rVert_2$. From Eq.~\eqref{eq:mcc_gradient_hessian}, the residual-space score is
\begin{equation}
\boldsymbol\psi_\sigma(\mathbf e)
=\nabla_{\mathbf e}\rho_\sigma(\mathbf e)
=\frac{\mathbf e}{\sigma^2}
\exp\left(-\frac{\lVert\mathbf e\rVert_2^2}{2\sigma^2}\right).
\end{equation}
Its norm is the radial function
\begin{equation}
g(r)=\frac{r}{\sigma^2}\exp\left(-\frac{r^2}{2\sigma^2}\right),
\qquad
g'(r)=\frac{1}{\sigma^2}\exp\left(-\frac{r^2}{2\sigma^2}\right)
\left(1-\frac{r^2}{\sigma^2}\right).
\end{equation}
Thus $g$ increases on $[0,\sigma]$ and decreases on $[\sigma,\infty)$, so its maximum is $g(\sigma)=e^{-1/2}/\sigma$. Also $g(r)\to0$ as $r\to\infty$. This proves boundedness and redescending behavior in residual space.

The exact Hessian in Eq.~\eqref{eq:mcc_gradient_hessian} also implies global smoothness. Its transverse eigenvalues are bounded by $1/\sigma^2$ in magnitude. With $s=r^2/\sigma^2$, the radial eigenvalue has magnitude $e^{-s/2}|1-s|/\sigma^2$. For $0\leq s\leq1$, the dimensionless factor is at most one. For $s\geq1$, its maximum is $2e^{-3/2}<1$, attained at $s=3$. Therefore
\begin{equation}
\lVert\nabla^2_{\mathbf e}\rho_\sigma(\mathbf e)\rVert_{\mathrm{op}}
\leq \frac{1}{\sigma^2},
\end{equation}
and the score is globally $1/\sigma^2$-Lipschitz.

For the position-wise chunk objective
\begin{equation}
\ell_\sigma(\mathbf R)
=\frac1K\sum_{k=1}^K\rho_\sigma(\mathbf r_k/\sqrt D),
\label{eq:supp_positionwise_loss}
\end{equation}
the gradient at position $k$ is
\begin{equation}
\nabla_{\mathbf r_k}\ell_\sigma
=\frac{\mathbf r_k}{KD\sigma^2}
\exp\left(-\frac{\lVert\mathbf r_k\rVert_2^2}{2D\sigma^2}\right).
\label{eq:supp_positionwise_gradient}
\end{equation}
In comparison, a single correntropy penalty on the concatenated chunk gives
\begin{equation}
\nabla_{\mathbf r_k}\rho_\sigma(\operatorname{vec}(\mathbf R)/\sqrt{KD})
=\frac{\mathbf r_k}{KD\sigma^2}
\exp\left(-\frac{\sum_{i=1}^K\lVert\mathbf r_i\rVert_2^2}{2KD\sigma^2}\right).
\label{eq:supp_chunkwise_gradient}
\end{equation}
Equation~\eqref{eq:supp_positionwise_gradient} assigns each position a weight determined solely by its own residual, whereas Eq.~\eqref{eq:supp_chunkwise_gradient} shares a weight across all positions. The position-wise construction therefore preserves the weights of other positions when an individual residual increases. \hfill$\square$

\subsection{Proof of Joint Exposure--Influence Control}
\label{sec:supp_joint_stability}

\noindent\textit{Proof.} At a fixed curriculum stage, $p$ is the mixture weight of the perturbed component. For a residual chunk $\mathbf R$, the corresponding scaled quadratic loss is
\begin{equation}
\ell_{\mathrm{quad},\sigma}(\mathbf R)
=\frac{1}{2KD\sigma^2}\sum_{k=1}^K\lVert\mathbf r_k\rVert_2^2.
\label{eq:supp_scaled_quadratic_loss}
\end{equation}
Using Eq.~\eqref{eq:supp_positionwise_gradient} with $w_\sigma(\mathbf r_k)=\exp(-\lVert\mathbf r_k\rVert_2^2/(2D\sigma^2))$ gives
\begin{equation}
\begin{aligned}
\nabla_{\mathbf r_k}(p\ell_\sigma)
&=\frac{p}{K\sqrt D}\boldsymbol\psi_\sigma(\mathbf r_k/\sqrt D)\\
&=p w_\sigma(\mathbf r_k)\frac{\mathbf r_k}{KD\sigma^2}\\
&=p w_\sigma(\mathbf r_k)\nabla_{\mathbf r_k}\ell_{\mathrm{quad},\sigma}.
\end{aligned}
\label{eq:supp_joint_residual_gradient}
\end{equation}
By Proposition~\ref{prop:bounded_influence}, $\lVert\boldsymbol\psi_\sigma(\mathbf e)\rVert_2\leq e^{-1/2}/\sigma$, yielding
\begin{equation}
\lVert\nabla_{\mathbf r_k}(p\ell_\sigma)\rVert_2
\leq\frac{pe^{-1/2}}{K\sqrt D\,\sigma}.
\label{eq:supp_joint_residual_bound}
\end{equation}
The bound is attained at $\lVert\mathbf r_k\rVert_2=\sqrt D\,\sigma$. The corresponding exposure-weighted quadratic gradient has norm
\begin{equation}
\lVert\nabla_{\mathbf r_k}(p\ell_{\mathrm{quad},\sigma})\rVert_2
=\frac{p\lVert\mathbf r_k\rVert_2}{KD\sigma^2},
\label{eq:supp_exposure_quadratic_gradient}
\end{equation}
which grows without bound over residual space for any fixed $p>0$. Thus the joint factor $p w_\sigma(\mathbf r_k)$ combines exposure control with residual-dependent attenuation.

At parameter values where the residual maps are differentiable, the chain rule gives
\begin{equation}
\nabla_\theta(p\ell_\sigma)
=\frac{1}{KD\sigma^2}\sum_{k=1}^K p w_\sigma(\mathbf r_k)\mathbf J_k^{\mathsf T}\mathbf r_k,
\label{eq:supp_joint_parameter_gradient}
\end{equation}
where $\mathbf J_k=\partial\mathbf r_k/\partial\theta$. The joint factor therefore also weights the contribution of each position to the parameter gradient.

The AC-MCC penalty takes values in $[0,1]$, so both $\mathcal R_0(\theta)$ and $\mathcal R_Q(\theta)$ take values in $[0,1]$. For $0<p<1$, the comparison $\mathcal R_{p,Q}(\theta)\leq\mathcal R_{p,Q}(\theta_0)$ implies
\begin{equation}
\begin{aligned}
&(1-p)\big[\mathcal R_0(\theta)-\mathcal R_0(\theta_0)\big]\\
&\qquad\leq p\big[\mathcal R_Q(\theta_0)-\mathcal R_Q(\theta)\big].
\end{aligned}
\label{eq:supp_mixed_risk_comparison}
\end{equation}
Dividing by $1-p$ and using the boundedness of $\mathcal R_Q$ yields
\begin{equation}
\begin{aligned}
\mathcal R_0(\theta)-\mathcal R_0(\theta_0)
&\leq\frac{p}{1-p}\big[\mathcal R_Q(\theta_0)-\mathcal R_Q(\theta)\big]\\
&\leq\frac{p}{1-p}.
\end{aligned}
\label{eq:supp_clean_risk_bound}
\end{equation}
When $\theta_0$ minimizes $\mathcal R_0$ over the same parameter set, $\mathcal R_0(\theta)-\mathcal R_0(\theta_0)\geq0$, so $\mathcal R_Q(\theta)\leq\mathcal R_Q(\theta_0)$. \hfill$\square$

\section{Native Residuals for Continuous-Action Models}
\label{sec:supp_native_residuals}

At environment timestep $t$, the policy conditions on $\mathbf x_t=(o_t,s_t,l)$, comprising visual observations, robot state, and language instructions. The expert chunk is $\mathbf A_t=[\mathbf a_{t,1},\ldots,\mathbf a_{t,K}]\in\mathbb R^{K\times D}$, with horizon $K$ and action dimension $D$. We use $\tau$ to index diffusion or flow time in generative policies.

Direct regression, diffusion, and flow matching define their training residuals in action, noise-prediction, and velocity space, respectively. AC-MCC operates on the corresponding vector residual. The generative policies reconstruct an action estimate from their native predictions when applying output-action perturbations in normalized control space.

\subsection{Direct Action Regression}

A direct policy predicts $\widehat{\mathbf A}_t=\pi_\theta(\mathbf x_t)$ and conventionally minimizes
\begin{equation}
\mathcal L_{\mathrm{reg}}=\frac{1}{2K}\left\lVert\pi_\theta(\mathbf x_t)-\mathbf A_t\right\rVert_F^2.
\end{equation}
Its native residual is the action-space error
\begin{equation}
\mathbf r_{t,k}^{\mathrm{reg}}=\widehat{\mathbf a}_{t,k}-\mathbf a_{t,k}.
\end{equation}
AC-MCC replaces each position-wise half-squared penalty with $\rho_\sigma(\mathbf r_{t,k}^{\mathrm{reg}}/\sqrt D)$.

\textbf{Action-space perturbation.} Let $\mathcal P_\xi$ denote a perturbation operator in normalized control space, parameterized by sampled noise or other operator-specific random variables $\xi$. Applying the operator to the estimated chunk gives the residual against the demonstrated actions:
\begin{equation}
\mathbf e_{\mathrm{act}}=\mathcal P_\xi(\widehat{\mathbf A}_t)-\mathbf A_t.
\end{equation}
For direct regression, an additive perturbation $\mathcal P_\xi(\widehat{\mathbf A}_t)=\widehat{\mathbf A}_t+\boldsymbol\eta$ yields the position-wise residual $\mathbf r_{t,k}^{\mathrm{reg}}+\boldsymbol\eta_k$.

\subsection{Diffusion Noise Prediction}

At diffusion time $\tau\in[0,1]$, the noisy expert chunk is
\begin{equation}
\mathbf A_t^\tau=\alpha_\tau\mathbf A_t+\sigma_\tau\boldsymbol\epsilon,
\qquad \boldsymbol\epsilon\sim\mathcal N(\mathbf0,\mathbf I).
\end{equation}
Under noise prediction, the conventional objective is
\begin{equation}
\mathcal L_{\mathrm{diff}}=\frac{1}{2K}\mathbb E_{\tau,\boldsymbol\epsilon}\!\left[
\left\lVert\epsilon_\theta(\mathbf A_t^\tau,\tau,\mathbf x_t)-\boldsymbol\epsilon\right\rVert_F^2
\right],
\end{equation}
The native residual at position $k$ is
\begin{equation}
\mathbf r_{t,k}^{\mathrm{diff}}=\epsilon_\theta(\mathbf A_t^\tau,\tau,\mathbf x_t)_k-\boldsymbol\epsilon_{t,k}.
\end{equation}
AC-MCC applies the robust penalty to the dimension-normalized noise-prediction residual at each position.

\textbf{Action reconstruction from noise prediction.} At the sampled diffusion time, we reconstruct the action chunk by inverting the forward noising relation with $\widehat{\boldsymbol\epsilon}_\theta=\epsilon_\theta(\mathbf A_t^\tau,\tau,\mathbf x_t)$. For $\alpha_\tau>0$, the clean-action estimate is
\begin{equation}
\begin{aligned}
\widehat{\mathbf A}_{t,0}&=\frac{\mathbf A_t^\tau-\sigma_\tau\widehat{\boldsymbol\epsilon}_\theta}{\alpha_\tau}\\
&=\mathbf A_t-\frac{\sigma_\tau}{\alpha_\tau}(\widehat{\boldsymbol\epsilon}_\theta-\boldsymbol\epsilon).
\end{aligned}
\end{equation}
For variance-preserving diffusion, $\alpha_\tau=\sqrt{\bar\alpha_\tau}$ and $\sigma_\tau=\sqrt{1-\bar\alpha_\tau}$. The reconstruction error scales the native noise-prediction error by $-\sigma_\tau/\alpha_\tau$, amplifying its magnitude when $\alpha_\tau$ is small relative to $\sigma_\tau$. The action-space residual after perturbation is
\begin{equation}
\mathbf e_{\mathrm{act}}=\mathcal P_\xi(\widehat{\mathbf A}_{t,0})-\mathbf A_t.
\end{equation}
The reconstruction derivative with respect to $\widehat{\boldsymbol\epsilon}_\theta$ is $-(\sigma_\tau/\alpha_\tau)\mathbf I$. For a differentiable action operator, with the sampled perturbation fixed, backpropagation through the action-space loss includes both the operator Jacobian and this reconstruction factor. At inference, the policy generates actions using iterative reverse denoising.

\subsection{Conditional Flow Matching}
\label{sec:supp_flow_matching}

For $\mathbf Z\sim\mathcal N(\mathbf0,\mathbf I)$ and $\tau\sim\mathcal U(0,1)$, consider the linear conditional path
\begin{equation}
\mathbf A_t^\tau=(1-\tau)\mathbf Z+\tau\mathbf A_t,
\qquad
\mathbf u_t^\tau=\frac{\mathrm d\mathbf A_t^\tau}{\mathrm d\tau}=\mathbf A_t-\mathbf Z.
\end{equation}
The conventional flow-matching loss is
\begin{equation}
\mathcal L_{\mathrm{FM}}=\frac{1}{2K}\mathbb E_{\tau,\mathbf Z}\!\left[
\left\lVert v_\theta(\mathbf A_t^\tau,\tau,\mathbf x_t)-\mathbf u_t^\tau\right\rVert_F^2
\right],
\end{equation}
with native residual
\begin{equation}
\mathbf r_{t,k}^{\mathrm{FM}}=v_\theta(\mathbf A_t^\tau,\tau,\mathbf x_t)_k-\mathbf u_{t,k}^\tau.
\end{equation}
At inference, actions are generated by integrating the conditional ODE
\begin{equation}
\frac{\mathrm d\mathbf A_t^\tau}{\mathrm d\tau}=v_\theta(\mathbf A_t^\tau,\tau,\mathbf x_t),
\qquad \mathbf A_t^0\sim\mathcal N(\mathbf0,\mathbf I),
\end{equation}
from $\tau=0$ to $\tau=1$.

For samples supervised in the native prediction space, AC-MCC evaluates the normalized velocity residual at each chunk position.

\textbf{Action reconstruction from velocity prediction.} We estimate the endpoint of the linear conditional path from the predicted velocity at the sampled interpolation time:
\begin{equation}
\begin{aligned}
\widehat{\mathbf A}_t&=\mathbf A_t^\tau+(1-\tau)\widehat{\mathbf u}_\theta\\
&=\mathbf A_t+(1-\tau)(\widehat{\mathbf u}_\theta-\mathbf u_t^\tau),
\end{aligned}
\end{equation}
Here, $\widehat{\mathbf u}_\theta=v_\theta(\mathbf A_t^\tau,\tau,\mathbf x_t)$. The reconstructed action-space residual is
\begin{equation}
\mathbf e_{\mathrm{act}}=\mathcal P_\xi(\widehat{\mathbf A}_t)-\mathbf A_t.
\end{equation}
Substituting the target velocity into the reconstruction recovers $\mathbf A_t$ exactly. The residual before applying the action perturbation is $(1-\tau)(\widehat{\mathbf u}_\theta-\mathbf u_t^\tau)$, and the reconstruction derivative with respect to $\widehat{\mathbf u}_\theta$ is $(1-\tau)\mathbf I$. For a fixed velocity residual, the factor $1-\tau$ attenuates the reconstruction error and its sensitivity to the predicted velocity near the endpoint.

For Qwen-$\pi_0$, both MSE and AC-MCC use the following residual selection rule at each chunk position:
\begin{equation}
\mathbf r_{t,k}^{\mathrm{sel}}=
\begin{cases}
[\mathcal P_\xi(\widehat{\mathbf A}_t)-\mathbf A_t]_k, & \text{action active},\\
\mathbf r_{t,k}^{\mathrm{FM}}, & \text{otherwise}.
\end{cases}
\end{equation}
Samples with an active action channel use the perturbed prediction in normalized control space. Clean samples and those with only observation and environment perturbations use the native velocity residual, which retains velocity supervision near the endpoint where action reconstruction introduces the factor $1-\tau$.

\subsection{Unified Quadratic Form}

For $m\in\{\mathrm{reg},\mathrm{diff},\mathrm{FM}\}$, let $\boldsymbol\xi_m$ collect the formulation-specific random variables. The three native objectives share the following quadratic form:
\begin{equation}
\mathcal L_{\mathrm{quad}}^{(m)}=\mathbb E_{t,\boldsymbol\xi_m}\!\left[
\frac1K\sum_{k=1}^K\frac12\lVert\mathbf r_{t,k}^{(m)}\rVert_2^2
\right].
\end{equation}
AC-MCC evaluates $\rho_\sigma(\mathbf r_{t,k}^{(m)}/\sqrt D)$ using the selected residual in native prediction or normalized action space, according to the active perturbation channels. The corresponding local quadratic penalty is $\lVert\mathbf r_{t,k}^{(m)}\rVert_2^2/(2D\sigma^2)$.

\section{Detailed SRCT Formulation}
\label{sec:supp_srct}

\begin{table}[!t]
\centering
\begin{minipage}{\linewidth}
\captionsetup{position=top,skip=5pt}
\caption{Operator-specific perturbation settings at low, medium, and high severity. Action-noise parameters are defined in normalized control space, and environment parameters are sampled from the reported intervals.}
\label{tab:supp_severity}
\centering
\small
\setlength{\tabcolsep}{3.5pt}
\begin{tabularx}{\linewidth}{@{}l>{\raggedright\arraybackslash}Xccc@{}}
\toprule
Channel & Perturbation (parameter) & Low & Medium & High \\
\midrule
Observation & Blur (kernel/$\sigma$) & 9$\times$9 / 3 & 15$\times$15 / 5 & 31$\times$31 / 9 \\
Observation & Image shift (ratio) & 0.10 & 0.20 & 0.30 \\
Observation & Rotation (angle) & $\pm20^\circ$ & $\pm40^\circ$ & $\pm60^\circ$ \\
Observation & Color jitter (brightness) & [0.05,2.5] & [0.02,3.0] & [0.00,4.0] \\
Action & Gaussian (std.) & 0.18 & 0.35 & 0.55 \\
Action & Uniform (amplitude) & 0.25 & 0.45 & 0.70 \\
Action & Salt-and-pepper (probability) & 0.12 & 0.25 & 0.40 \\
Action & Impulse (probability/amplitude) & 0.20/0.45 & 0.35/0.70 & 0.50/1.00 \\
Environment & Shadow (darkness/coverage) & [0.12,0.35]/[0.45,0.60] & [0.05,0.25]/[0.60,0.78] & [0.00,0.15]/[0.72,0.92] \\
Environment & Object occlusion (coverage) & [0.28,0.40] & [0.42,0.56] & [0.58,0.76] \\
\bottomrule
\end{tabularx}
\end{minipage}
\end{table}

For a batch $\mathcal B$ sampled at curriculum step $j$, the loss is
\begin{equation}
\ell_{\mathrm{AC}}^{(m)}(\theta;\mathcal B)
=\frac{1}{|\mathcal B|K}\sum_{b\in\mathcal B}\sum_{k=1}^K
\rho_\sigma(\mathbf r_{b,k}^{(m)}/\sqrt D),
\end{equation}
where $\mathbf r_{b,k}^{(m)}$ is selected according to the rule in Appendix~\ref{sec:supp_native_residuals}. At step $j$, the sampling state is
\begin{equation}
\mathcal C_j=(p_j,\mathcal A_j,\mathcal S_j,q_j),
\end{equation}
where $\mathcal A_j$ denotes the active operator set and $\mathcal S_j$ the allowed severity levels. The probability $p_j$ controls perturbation exposure, and $q_j$ controls cross-channel composition conditioned on perturbation. The expected training loss is
\begin{equation}
\mathcal L_j^{(m)}(\theta)
=\mathbb E_{\mathcal B\sim(\mathcal D_{\mathrm{clean}},\mathcal P_j)}
\left[\ell_{\mathrm{AC}}^{(m)}(\theta;\mathcal B)\right],
\end{equation}
where trajectories are drawn from $\mathcal D_{\mathrm{clean}}$ and perturbation conditions from $\mathcal P_j$. The distribution $\mathcal P_j$ assigns probabilities $1-p_j$, $p_j(1-q_j)$, and $p_jq_j$ to clean, atomic, and compositional conditions, respectively. For each active channel, an operator is drawn from the corresponding perturbation family and its intensity is sampled from the allowed severity levels.

\subsection{Stage Transitions}

Stage~I learns the nominal observation--language--action mapping from clean demonstrations. Stage~II-P1 applies one perturbation channel per sample, and Stage~II-P2 activates two channels in 90\% of the samples and all three in 10\%. Stage~III draws 90\% clean samples and 10\% two-channel compositions at low or medium severity, maintaining exposure to joint disturbances during recovery. The expert demonstrations serve as targets throughout the curriculum.

For Qwen-$\pi_0$, the 36{,}000-step schedule in Table~\ref{tab:supp_schedule} uses a fixed batch size. Weighting the sampling probabilities by stage length gives expected sample fractions of 39.2\% clean, 33.3\% atomic, 25.0\% two-channel, and 2.5\% three-channel examples over the complete curriculum. Recovery contributes 900 batch-equivalent updates of two-channel perturbations in expectation.

\subsection{Discrete Severity Sampling}

Each active channel samples uniformly from low, medium, and high severity during Stages~II-P1 and II-P2 and from low and medium severity during Stage~III. Severity is specified through operator-specific parameters: Table~\ref{tab:supp_severity} uses increasing kernel sizes and standard deviations for blur and increasing standard deviations in normalized control space for Gaussian action noise. Recovery reduces both the frequency and severity range of the sampled perturbations.

\begin{table}[H]
\centering
\begin{minipage}{0.92\linewidth}
\captionsetup{position=top,skip=5pt}
\caption{Perturbation-wise TSR (\%) under medium-severity atomic perturbations.}
\label{tab:supp_robust_compare_avg}
\centering
\small
\setlength{\tabcolsep}{0.9mm}
\begin{tabular*}{\linewidth}{@{\extracolsep{\fill}}llcccc@{}}
\toprule
Ch. & Perturbation & CronusVLA & LaRA-VLA & StableVLA & Ours \\
\midrule
\multirow{4}{*}{Obs.}
& Blur         & 12.3 & 33.4 & 44.9 & \textbf{95.9} \\
& Rotation     & 28.4 & 60.4 & 62.8 & \textbf{97.6} \\
& Color jitter & 82.7 & 86.0 & 91.8 & \textbf{95.6} \\
& Image shift  & 52.8 & 63.2 & 82.6 & \textbf{92.8} \\
\cmidrule(lr){1-6}
\multirow{4}{*}{Act.}
& Uniform      & 20.2 & 82.4 & 71.0 & \textbf{85.8} \\
& Salt-and-pepper & 19.4 & \textbf{60.5} & 56.6 & 59.8 \\
& Gaussian     & 2.1  & 56.5 & 56.3 & \textbf{59.9} \\
& Impulse      & 1.6  & 81.0 & 76.0 & \textbf{83.1} \\
\cmidrule(lr){1-6}
\multirow{2}{*}{Env.}
& Shadow       & 0.7  & 71.8 & 81.5 & \textbf{96.1} \\
& Object occl. & 0.1  & 11.0 & 52.8 & \textbf{93.6} \\
\bottomrule
\end{tabular*}
\end{minipage}
\end{table}

\section{Perturbation Configurations and Training Schedule}
\label{sec:supp_config}

Table~\ref{tab:supp_severity} lists the atomic perturbations for Qwen-$\pi_0$ training and evaluation. Blur, rotation, color jitter, and image shift alter observation sharpness, spatial alignment, or appearance. Action perturbations operate on the predicted chunk in normalized control space. Shadow and object occlusion use 2D overlays to modify local visibility. Atomic tests use medium severity, and compositional and held-out tests use low severity. All training severity levels are examined for the four observation operators in Appendix~\ref{sec:supp_additional_simulation}.

\begin{table}[H]
\centering
\begin{minipage}{\linewidth}
\captionsetup{position=top,skip=5pt}
\caption{SRCT training schedule. L/M/H denote the low-, medium-, and high-severity settings in Table~\ref{tab:supp_severity}. The composition probability is conditional on sampling a perturbed example.}
\label{tab:supp_schedule}
\centering
\small
\setlength{\tabcolsep}{4pt}
\begin{tabular*}{\linewidth}{@{\extracolsep{\fill}}lccccc@{}}
\toprule
Stage & Steps & Mode & \shortstack{Clean\\probability} & \shortstack{Composition\\probability} & Severity \\
\midrule
I (clean acquisition) & 6{,}000 & Clean & 1.0 & -- & -- \\
II-P1 (atomic) & 12{,}000 & Single & 0.0 & 0.0 & L/M/H \\
II-P2 (compositional) & 9{,}000 & Two (90\%) / three (10\%) & 0.0 & 1.0 & L/M/H \\
III (clean-dominant recovery) & 9{,}000 & Clean / two channels & 0.9 & 1.0 & L/M \\
\bottomrule
\end{tabular*}
\end{minipage}
\end{table}

\noindent\textbf{Held-out perturbations.} Partial exposure uses exposure coefficients sampled from $\{0.70,0.85,1.00\}$ and normalized radius fractions from $\{1/6,1/4,1/3\}$. Observation salt-and-pepper noise uses probability 0.12. Constant action offsets and per-axis calibration bias use a magnitude of 0.10 in normalized control space. Light-direction strength is sampled from $[0.35,0.55]$, and the light-intensity factor from $[0.60,1.30]$. The six perturbations evaluate generalization to novel visual corruptions, systematic control errors, and changes in scene illumination. 

Table~\ref{tab:supp_schedule} specifies the training duration, perturbation probabilities, and available severity levels for each curriculum phase. Each LIBERO suite--condition score aggregates 50 closed-loop episodes for each of the ten tasks, giving 500 episodes per suite and condition. A panel with $N$ perturbations contains $4N$ equally weighted suite--condition scores. The ten-condition atomic evaluation comprises 20{,}000 episodes per policy. TSR gains and declines are absolute differences between the reported percentages.

\section{Comparison with Robust VLA Methods}
\label{sec:supp_robust_comparison}

We compare CAPE-VLA with CronusVLA~\cite{li2025cronusvla}, LaRA-VLA~\cite{bai2026lara}, and StableVLA~\cite{fu2026stablevla} using the medium-severity atomic perturbations in Table~\ref{tab:supp_robust_compare_avg}. Each baseline retains its original training pipeline. CAPE-VLA achieves a mean TSR of 86.0\%; StableVLA is the strongest competing method on average, with a mean TSR of 67.6\%. The largest gains over the best competing score are observed under blur and object occlusion, at 51.0\% and 40.8\%, respectively, followed by rotation at 34.8\%. CAPE-VLA averages 95.4\% TSR across the four observation conditions and ranks first under nine of the ten perturbations, including all observation and environment conditions. LaRA-VLA achieves the highest TSR under action salt-and-pepper noise, with 60.5\% compared with 59.8\% for CAPE-VLA. Gaussian and salt-and-pepper action noise also yield the lowest TSRs for CAPE-VLA, indicating that these direct control disturbances remain particularly challenging.

\section{Implementation Details}
\label{sec:supp_implementation}

\subsection{Simulation Experiments}

\noindent\textbf{Shared Settings.} BC-Transformer and BC-DP are the 20M Transformer and 100M diffusion policy, respectively. Both receive agent-view and eye-in-hand RGB frames resized to $128\times128$, together with gripper and joint states. A ResNet encoder with its final four layers removed is trained from scratch. BERT tokenization is used for instructions, which are truncated to 25 tokens and incorporated through FiLM conditioning. For the clean-task comparison, the architecture and training settings are fixed within each backbone while the residual penalty varies. Training augmentation independently perturbs brightness, contrast, saturation, and hue with magnitude 0.3 and adds image noise with standard deviation 0.1. Both models are trained for 50 epochs on one NVIDIA A100 GPU with AdamW, a batch size of 128, a learning rate of $1\times10^{-4}$, $\beta=(0.9,0.999)$, and weight decay $1\times10^{-4}$.

\noindent\textbf{BC-DP.} BC-DP combines a DiT-B diffusion head with a four-layer temporal Transformer. Action embeddings have dimension 64; the temporal module uses six attention heads and a maximum sequence length of 10. Each chunk contains the current 7-DoF action and nine future actions. Inference uses eight diffusion updates. AC-MCC uses $\sigma_{\mathrm{MCC}}=0.5$ on the native noise-prediction residual.

\noindent\textbf{BC-Transformer.} BC-Transformer uses four temporal layers, six attention heads, and a maximum sequence length of 10. A two-layer MLP with hidden width 1024 maps temporal features to 7-DoF actions. AC-MCC uses $\sigma_{\mathrm{MCC}}=0.5$ on direct action residuals.

\subsection{Large-Scale VLA Models}

\noindent\textbf{Qwen-$\pi_0$.} We use a 2B Qwen-$\pi_0$ with a continuous-action flow-matching head. Both clean-only training and CAPE-VLA run for 36{,}000 steps, using an action-chunk length of 8 and a global batch size of 128 on eight 80~GB NVIDIA A100 GPUs, with 16 samples per GPU. The backbone and action expert learning rates are $1\times10^{-5}$ and $1\times10^{-4}$, respectively. AdamW uses $\beta=(0.9,0.95)$, $\epsilon=1\times10^{-8}$, and weight decay $1\times10^{-8}$. Following 3{,}000 warm-up steps, the learning rate decays according to a cosine schedule with a minimum of $1\times10^{-6}$. CAPE-VLA follows the perturbation schedule in Table~\ref{tab:supp_schedule}. AC-MCC uses $\sigma_{\mathrm{MCC}}=10$ and the residual selection rule in Appendix~\ref{sec:supp_native_residuals}. Stage-wise evaluations use checkpoints at 6{,}000, 27{,}000, and 36{,}000 steps for Stages~I, II, and III, respectively.

\subsection{Correntropy Bandwidth Selection}

We select the correntropy bandwidth for each backbone based on clean TSR, evaluating three candidates as reported in Table~\ref{tab:supp_bandwidth}. The bandwidth $\sigma=\sigma_{\mathrm{MCC}}$ determines the range of residual magnitudes over which the exponential weight is appreciable and sets the gradient scale through $1/\sigma^2$. Its numerical value depends on the scale of the selected action, noise-prediction, or velocity residual.

The smallest tested bandwidth yields 0\% clean TSR for all three backbones. Narrow kernels concentrate supervision around zero, and the exponential decay can sharply attenuate gradients for residuals outside this region. Increasing the bandwidth beyond the selected value reduces clean TSR by 3.4\% for the Transformer, 2.5\% for the diffusion policy, and 0.9\% for Qwen-$\pi_0$. The intermediate candidate achieves the highest clean TSR in each case.

\begin{table}[H]
\centering
\begin{minipage}{0.74\linewidth}
\captionsetup{position=top,skip=5pt}
\caption{Sensitivity of clean LIBERO TSR (\%) to the correntropy bandwidth. Each cell gives $\sigma_{\mathrm{MCC}}$ / TSR. Boldface marks the setting selected for each architecture.}
\label{tab:supp_bandwidth}
\centering
\small
\setlength{\tabcolsep}{3pt}
\renewcommand{\arraystretch}{1.08}
\begin{tabular*}{\linewidth}{@{\extracolsep{\fill}}lrrr@{}}
\toprule
 & \multicolumn{3}{c@{}}{$\sigma_{\mathrm{MCC}}$ / TSR (\%)} \\
\cmidrule(l){2-4}
Architecture & Smaller & Selected & Larger \\
\midrule
Transformer & 0.1 / 0.0  & \textbf{0.5 / 58.4} & 1 / 55.0 \\
Diffusion   & 0.05 / 0.0 & \textbf{0.5 / 82.3} & 1 / 79.8 \\
Qwen-$\pi_0$ & 5 / 0.0   & \textbf{10 / 97.2}  & 15 / 96.3 \\
\bottomrule
\end{tabular*}
\end{minipage}
\end{table}

\subsection{Real-World Experiments}

\begin{figure}[H]
\centering
\includegraphics[width=0.85\linewidth]{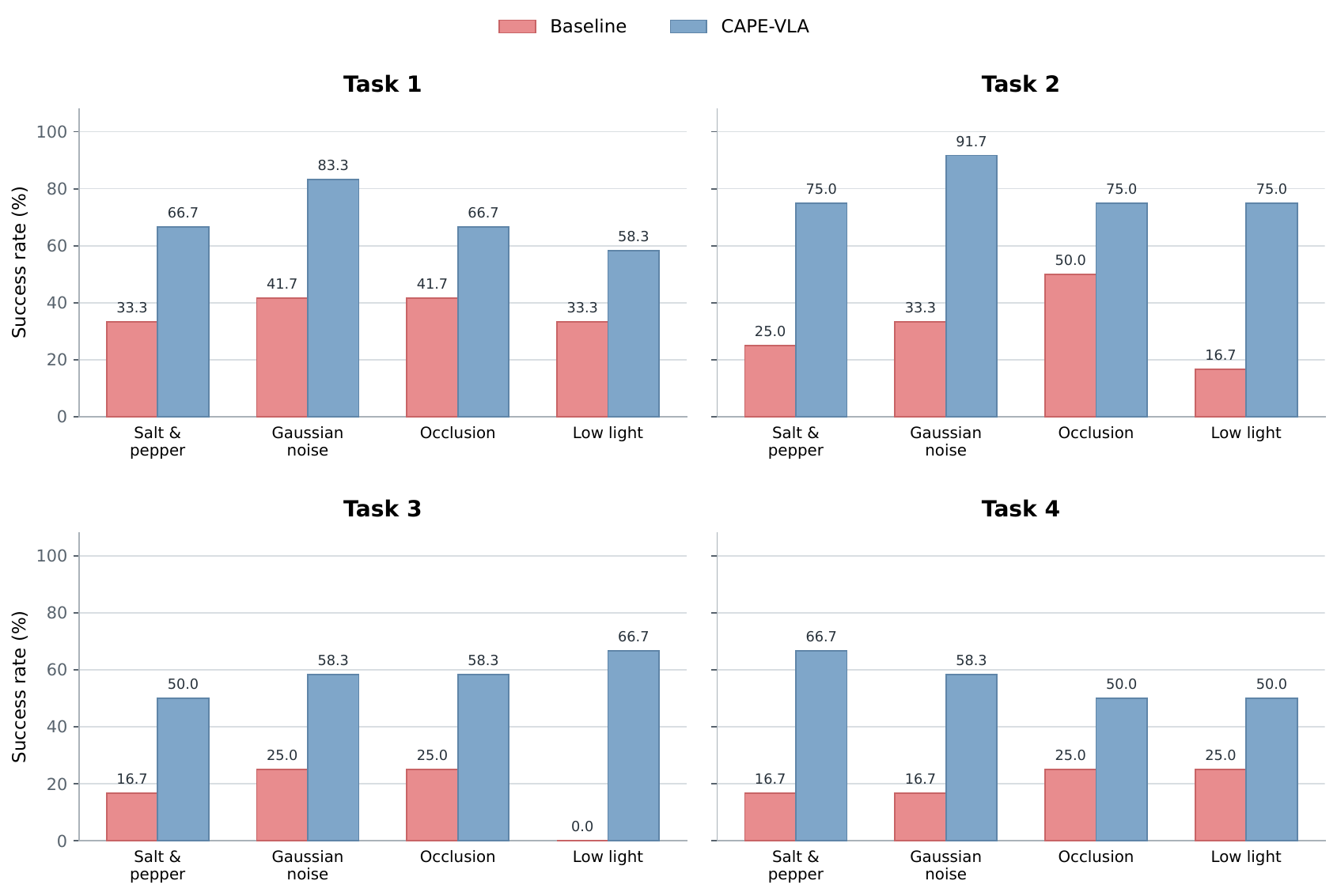}
\caption{Task- and perturbation-specific real-world TSR (\%). Each bar is estimated from 12 physical rollouts.}
\label{fig:supp_real_world}
\end{figure}

\noindent\textbf{Qwen-$\pi_0$.} Real-world policies are fine-tuned from Qwen-$\pi_0$ for 10{,}000 steps on four NVIDIA A100 GPUs, with an action-chunk length of 32 and a global batch size of 64. AdamW uses a learning rate of $1\times10^{-4}$, weight decay $1\times10^{-5}$, and a warm-up fraction of 0.05. We freeze the language backbone and vision tower and update the multimodal projector and flow-matching action head. Both methods use the same optimization and compute budgets. The AC-MCC bandwidth is $\sigma_{\mathrm{MCC}}=10$. Each manipulation task has 100 expert demonstrations recorded at 15~Hz using a Kinova Gen3 arm, a Robotiq 2F-85 gripper, and an OmniVision OV5640 RGB camera.

\section{Detailed Real-World Perturbation Results}
\label{sec:supp_real_world}

The four physical manipulation tasks comprise two single-object placement tasks (placing corn onto a plate and putting a cube into a bowl) and two tasks involving successive manipulation of multiple objects (transferring carrot and eggplant onto a plate and stacking cola cans). We evaluate each task under salt-and-pepper noise, Gaussian noise, object occlusion, and low illumination. Each task--perturbation pair has 12 rollouts, giving 192 physical trials per method. Figure~\ref{fig:supp_real_world} presents TSR for each of the 16 task--perturbation pairs. CAPE-VLA improves TSR in all 16 conditions, including the tasks that require multiple manipulation steps. Across the full evaluation, mean TSR increases from 26.6\% to 65.6\%.

\begin{figure}[H]
\centering
\includegraphics[width=0.86\linewidth]{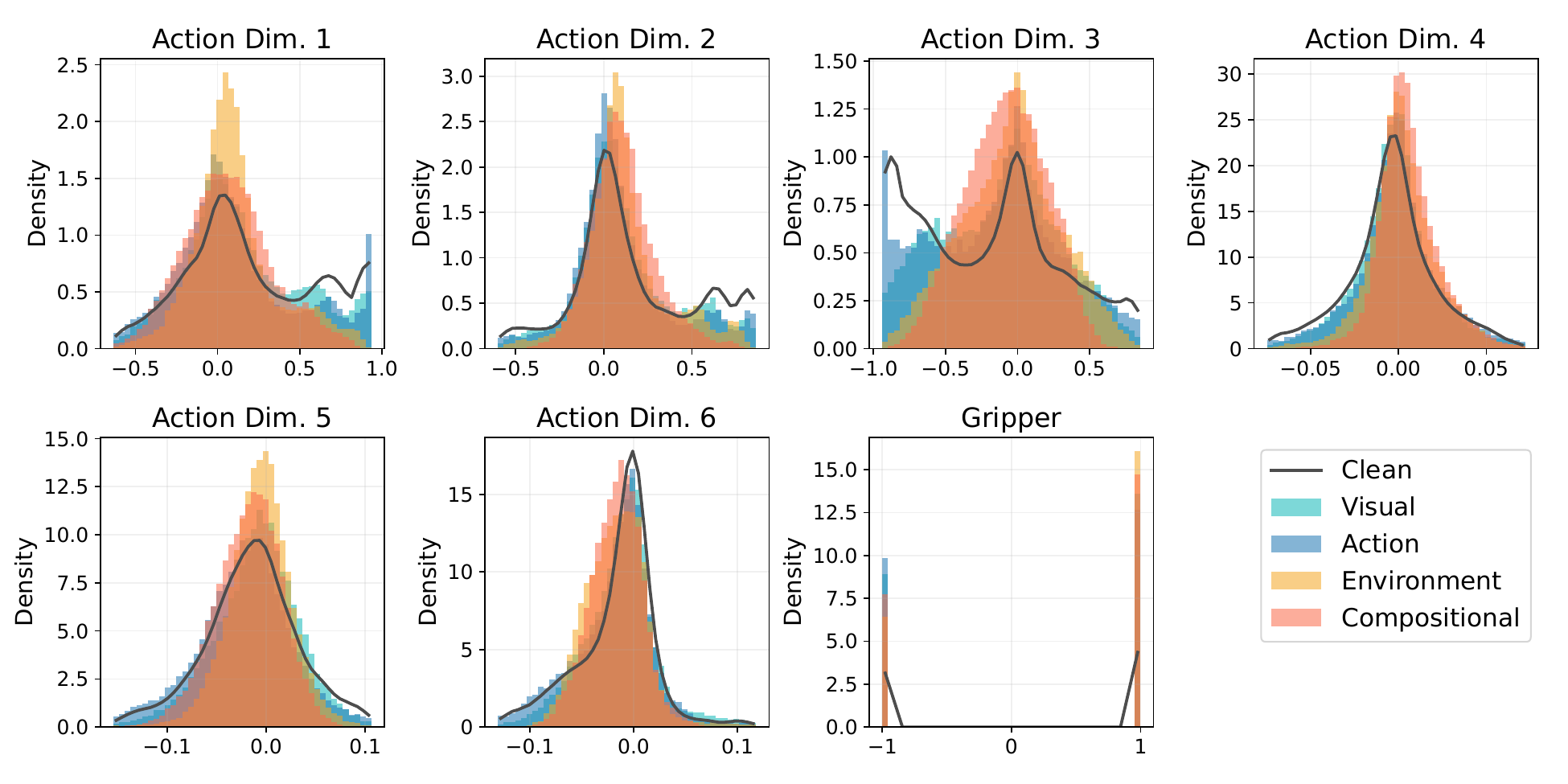}
\caption{Per-dimension action marginals of the baseline under matched clean and perturbed conditions.}
\label{fig:supp_mse_density}
\end{figure}

\begin{figure}[H]
\centering
\includegraphics[width=0.86\linewidth]{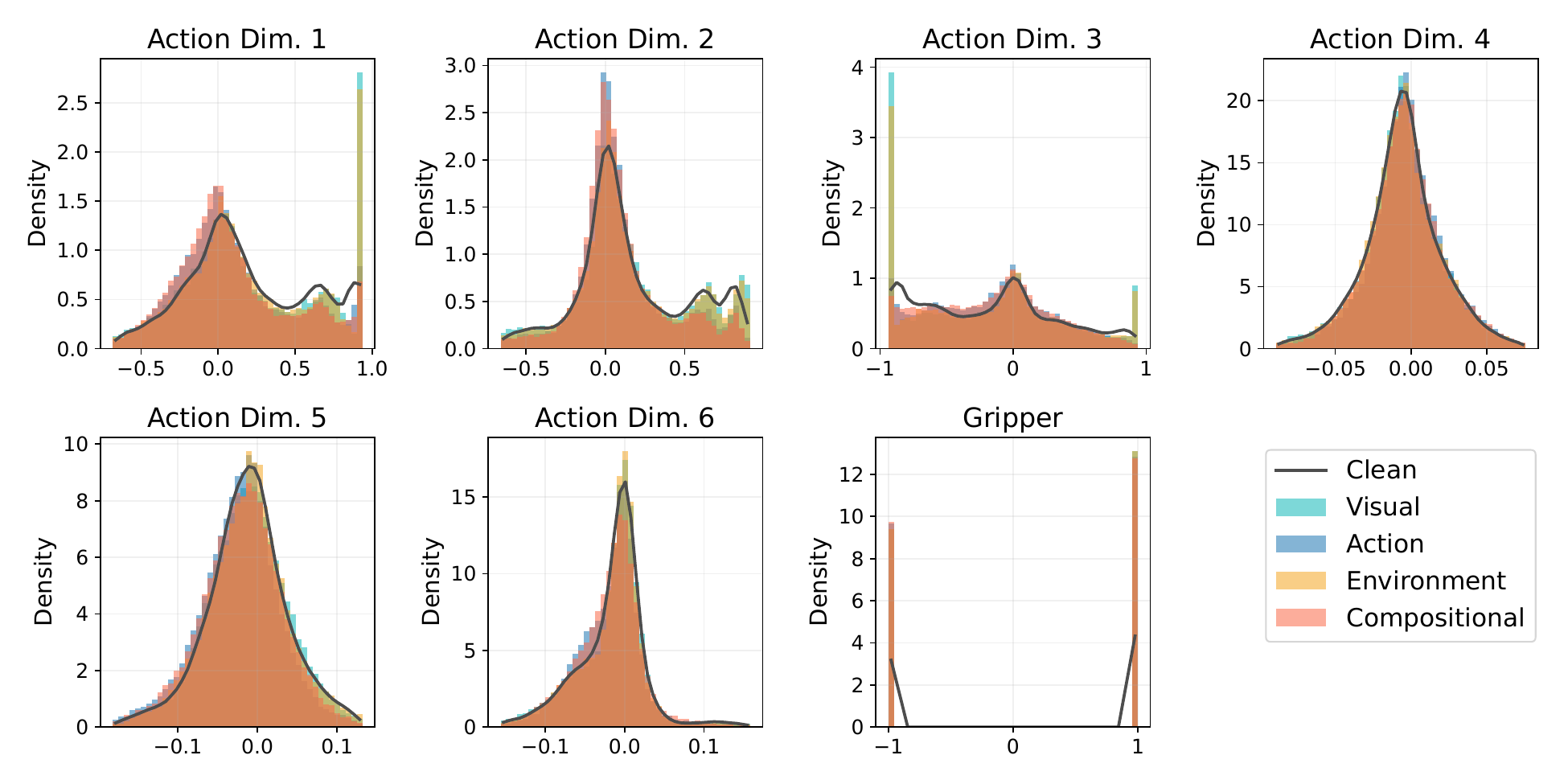}
\caption{Per-dimension action marginals of CAPE-VLA under the conditions used in Figure~\ref{fig:supp_mse_density}.}
\label{fig:supp_cape_density}
\end{figure}

\section{Additional Simulation Analyses}
\label{sec:supp_additional_simulation}

\subsection{Action-Distribution Diagnostics}
Figures~\ref{fig:supp_mse_density} and~\ref{fig:supp_cape_density} show per-dimension action distributions under matched clean and perturbed conditions. For each policy, we compare the perturbed action marginals with its own clean marginals to examine shifts in predicted action values and changes in their spread. Perturbations shift and broaden the baseline action marginals. The clean and perturbed marginals of CAPE-VLA remain more closely aligned, with smaller distributional changes under the tested perturbations.

\subsection{Robustness across Perturbation Severity}

To examine the effect of increasing perturbation intensity, we evaluate the same CAPE-VLA checkpoint under four observation perturbations at the three severity levels used during SRCT. Table~\ref{tab:supp_severity_results} reports the resulting TSRs across the four LIBERO suites.

\begin{table}[H]
\centering
\begin{minipage}{0.91\linewidth}
\captionsetup{position=top,skip=5pt}
\caption{CAPE-VLA TSR (\%) under observation perturbations at low, medium, and high severity. Each suite entry averages 10 tasks with 50 closed-loop episodes per task. Bold marks the highest TSR for each perturbation within each column.}
\label{tab:supp_severity_results}
\centering
\small
\renewcommand{\arraystretch}{0.90}
\setlength{\tabcolsep}{2.5pt}
\begin{tabular*}{\linewidth}{@{\extracolsep{\fill}}llrrrrr@{}}
\toprule
Perturbation & Severity & Spatial & Object & Goal & Long & Avg. \\
\midrule
\multirow{3}{*}{Blur}
& Low    & \textbf{96.0} & \textbf{99.8} & \textbf{97.2} & \textbf{93.4} & \textbf{96.6} \\
& Medium & 95.6 & 98.2 & 96.6 & 93.0 & 95.9 \\
& High   & 94.8 & 99.2 & 95.8 & 91.6 & 95.4 \\
\cmidrule(lr){1-7}
\multirow{3}{*}{Rotation}
& Low    & \textbf{96.4} & 99.6 & 97.2 & 93.0 & 96.6 \\
& Medium & 96.2 & \textbf{99.8} & \textbf{98.0} & \textbf{96.2} & \textbf{97.6} \\
& High   & 94.6 & 99.2 & 96.8 & 91.8 & 95.6 \\
\cmidrule(lr){1-7}
\multirow{3}{*}{Color jitter}
& Low    & 94.6 & \textbf{99.6} & \textbf{97.2} & \textbf{92.6} & \textbf{96.0} \\
& Medium & \textbf{94.8} & 98.6 & 96.8 & 92.0 & 95.6 \\
& High   & 94.2 & 98.6 & 95.4 & 91.4 & 94.9 \\
\cmidrule(lr){1-7}
\multirow{3}{*}{Image shift}
& Low    & \textbf{94.2} & \textbf{98.4} & \textbf{96.8} & \textbf{93.0} & \textbf{95.6} \\
& Medium & 92.8 & 94.6 & 93.0 & 90.8 & 92.8\\
& High   & 90.4 & 94.0 & 91.8 & 87.8 & 91.0 \\
\bottomrule
\end{tabular*}
\end{minipage}
\end{table}

At the highest severity, mean TSR reaches 95.4\% for blur, 95.6\% for rotation, 94.9\% for color jitter, and 91.0\% for image shift. From low to high severity, the TSRs of blur, rotation, and color jitter decrease by 1.2\%, 1.0\%, and 1.1\%, respectively. Image shift is more sensitive to severity, with mean TSR falling by 4.6\%, from 95.6\% to 91.0\%. Under high-severity image shift, the Long suite attains 87.8\% TSR and the Object suite attains 94.0\%, indicating a greater sensitivity of long-horizon manipulation to large image translations.

\subsection{Role of Clean-Dominant Recovery}

Table~\ref{tab:supp_no_recovery} reports medium-severity atomic TSR at the Stage~II checkpoint. Comparing these results with the final CAPE-VLA checkpoint reveals how recovery changes robustness across perturbation channels. Mean clean TSR increases from 93.5\% after Stage~I to 95.2\% after Stage~II and 96.8\% after Stage~III. Table~\ref{tab:clean_stage_results} in the main paper shows that recovery yields the largest gains in Goal and Long, at 3.0\% each. Object TSR rises from 99.0\% to 99.6\%, while Spatial TSR changes from 96.0\% to 95.8\%. The two suites with the lowest clean TSRs after perturbation adaptation benefit most from recovery.

\begin{table}[H]
\centering
\begin{minipage}{0.92\linewidth}
\captionsetup{position=top,skip=5pt}
\caption{Medium-severity atomic TSR (\%) immediately before clean-dominant recovery.}
\label{tab:supp_no_recovery}
\centering
\small
\renewcommand{\arraystretch}{0.88}
\begin{tabular*}{\linewidth}{@{\extracolsep{\fill}}llrrrr@{}}
\toprule
Ch. & Perturbation & Spatial & Object & Goal & Long \\
\midrule
\multirow{4}{*}{Obs.}
& Blur             & 94.2 & 98.2 & 94.8 & 93.6 \\
& Rotation         & 95.6 & 99.4 & 95.4 & 92.6 \\
& Color jitter     & 93.0 & 98.4 & 93.2 & 91.4 \\
& Image shift      & 93.4 & 98.8 & 93.6 & 90.2 \\
\cmidrule(lr){1-6}
\multirow{4}{*}{Act.}
& Uniform          & 86.6 & 91.4 & 80.0 & 71.2 \\
& Salt-and-pepper  & 90.6 & 85.6 & 66.0 & 54.6 \\
& Gaussian         & 60.0 & 72.0 & 62.8 & 45.6 \\
& Impulse          & 78.0 & 94.0 & 78.2 & 71.8 \\
\cmidrule(lr){1-6}
\multirow{2}{*}{Env.}
& Shadow           & 93.8 & 98.0 & 93.2 & 92.2 \\
& Object occlusion & 92.8 & 97.2 & 91.6 & 84.8 \\
\bottomrule
\end{tabular*}
\end{minipage}
\end{table}

Across the matched medium-severity atomic conditions, mean TSR changes from 86.2\% to 86.0\% during recovery. Observation and environment TSR increase by 0.7\% and 1.85\%, respectively, while action TSR decreases by 2.15\%. Recovery improves seven perturbation-wise mean TSRs, including three observation, two action, and both environment conditions. Uniform and impulse action noise yield gains of 3.5\% and 2.55\%, respectively. Action salt-and-pepper noise exhibits the largest decline of 14.4\%, with TSR in the Goal suite falling from 66.0\% to 44.8\%. Image shift and Gaussian action noise show smaller declines of 1.2\% and 0.25\%, respectively. Clean-dominant recovery improves nominal performance and maintains a similar aggregate atomic TSR, with the reduced tolerance to action salt-and-pepper noise accounting for the principal robustness trade-off.

\end{document}